\documentclass[letterpaper]{article} 
\usepackage[preprint]{aaai2027}
\usepackage[hyphens]{url}  
\usepackage{graphicx} 
\usepackage{natbib}  
\usepackage{caption} 
\usepackage{booktabs}
\usepackage{array}
\usepackage{tikz}
\usetikzlibrary{arrows.meta,positioning,shapes.geometric}
\title{SWELL: Distilling LLM Judgment of Corporate Disclosure into Persistent Equity Characteristics\thanks{Extended version, with Appendices A to I, of the paper published in the Proceedings of the Thirty-Ninth Annual Conference on Innovative Applications of Artificial Intelligence (IAAI-27).}}

\author{
    Olivier Gandouet\textsuperscript{\rm 1}\thanks{Corresponding author: \texttt{ogandouet@prioritcapital.com}.},
    Paul Kelendji\textsuperscript{\rm 2},
    Armelle Jezequel\textsuperscript{\rm 2},
    Philip Gendreau\textsuperscript{\rm 2},\\
    Yuriy Bodjov\textsuperscript{\rm 2},
    Mouloud Belbahri\textsuperscript{\rm 3}
}
\affiliations{
    \textsuperscript{\rm 1}A-PRIORI AI Research Team, Priori-T Capital\\
    \textsuperscript{\rm 2}Quantitative Equity Research, TD Asset Management\\
    \textsuperscript{\rm 3}AI/ML Research, TD Insurance
}

\begin{document}

\maketitle

\begin{abstract}
Quantitative equity research increasingly requires company characteristics defined by complex semantic conditions, for example material adoption of generative AI tied to business strategy. Because these conditions resist encoding as structured ratios or keyword rules, they rarely become maintained, point-in-time variables. We present SWELL, a pilot application that translates natural-language intents into persistent equity characteristics at a low marginal cost, which makes a hypothesis about disclosure about as cheap to test as a ratio. SWELL distills an LLM's judgment on a small passage sample into a lightweight classifier over frozen embeddings, which then propagates that judgment across the disclosure corpus and subsequent filings without further LLM inference. An equity research team has used SWELL on S\&P~500 annual filings since December 2025, as a screening instrument and as a source of findings; each characteristic is validated against conventional factor exposures, temporal persistence, and external market sensitivities before promotion. Against an exhaustive LLM reading of every passage on sixteen intents, the distilled classifier is the closest of the methods with no recurring cost on fifteen; across the production library it exceeds embedding retrieval on 91\% of intents (61 of 67) under company-grouped cross-validation. The characteristics are persistent, and about half of their variance lies outside standard style and sector factors. We describe the system, the governance controls the pilot surfaced, and the work that remains before broader deployment.
\end{abstract}

\section{Introduction}

Quantitative investing relies on \emph{factors}: numeric characteristics computed for every company on a common basis. Classical factors are ratios of structured data; text-based factors, most often sentiment, are corpus averages built on dictionary methods \citep{loughran2011liability} or, more recently, on LLM scores of documents \citep{jha2024chatgpt}. Many characteristics analysts consider relevant are neither: they are semantic conditions on what a company discloses, for example whether generative AI adoption is materially tied to business strategy, or whether production depends on Taiwan.

A filing can discuss AI at length without evidence of material adoption; neither a keyword dictionary nor an embedding neighborhood, the basis of dense retrieval and reranking \citep{reimers2019sbert,karpukhin2020dpr,thakur2021beir,sun2023rankgpt}, can tell the difference. We borrow the term \emph{intent} from information retrieval, the information need behind a query's wording: a natural-language condition on what a company discloses, made operational by a passage-level scoring rubric (defined in Appendix~B) that governs labeling, training, and audit. Each such condition is a separate engineering project, so few become maintained point-in-time variables.

LLMs change the cost structure; three uses are common. \emph{Document-free parametric scoring} rates a named company from memory \citep{lopezlira2023chatgpt,jha2024chatgpt}: no infrastructure, but the training data can overlap the evaluation period (look-ahead contamination \citep{glasserman2023lookahead,gao2025lookahead,he2025chronological}) and prominent firms are covered better. \emph{Exhaustive document-grounded inference} scores every passage of every filing under the intent: faithful to what companies state, but the cost scales with the text (roughly 20 million tokens for one year of a 500-company universe), recurs with every filing, and every new intent requires a fresh pass over the corpus; reading a filing whole adds position bias \citep{liu2024lost}. \emph{Distillation} uses the LLM only to label a small sample of passages under a rubric, in the line of synthetic supervision for retrieval \citep{bonifacio2022inpars,dai2023promptagator,formal2021splade} and few-shot heads on frozen encoders \citep{tunstall2022setfit}; a lightweight classifier on frozen embeddings then reproduces that judgment across the corpus and every subsequent filing with no further LLM calls \citep{pangakis2024distill,gandouet2024distilled}; the compute saved is what lets the number of intents explored grow.

This paper introduces SWELL (Screening With Embedded Lightweight Learners), a pilot application built on distillation and used as a screening instrument. The LLM is only a passage-level annotator under an explicit rubric: it never scores a company from memory, which keeps what it knows beyond the filing date out of the characteristic. Its judgments are distilled into a classifier that produces point-in-time company characteristics, each returned with what it is. Some intents name an exposure that market data already measure, and a check on that independent data asks whether the characteristic agrees: rate sensitivity and oil reliance are recovered from return betas. Others name a condition with no market proxy, and the characteristic is the only measurement: Taiwan production location exists only in the text, and three quarters of the variance of workforce quality lies outside conventional descriptors. Others are prevalence findings: helium dependence has no passage above the rubric threshold, which is itself the answer. Each characteristic is checked before use against style and sector factors, for persistence, for return and risk association under false-discovery control, and against market data that enter nowhere in labeling or scoring, and is held behind promotion controls until it passes. The classifier, LDIC (LLM-Distilled Intent Classification), is deliberately simple and was validated on public retrieval benchmarks first. Prior work treats retrieval, LLM annotation, financial text signals, and distillation separately; this paper addresses the system-level path from a condition to a maintained point-in-time characteristic (the different routes are described in Appendix~I).

Four research questions organize our evaluation framework: \textbf{[RQ1. Fidelity]} Can limited LLM supervision be distilled into a classifier that approximates an exhaustive disclosure-grounded LLM assessment? \textbf{[RQ2. Alternatives]} How does it compare with retrieval, reranking, and document-free parametric scoring? \textbf{[RQ3. Validity]} Are the resulting characteristics persistent, distinct from conventional factors, and externally interpretable? \textbf{[RQ4. Governance]} Which failure modes appear when characteristics become cheap to generate, and which controls does pilot use require?

Our contributions are as follows.
\begin{enumerate}
    \item A pilot application that turns a natural-language intent into an auditable, disclosure-derived characteristic from a rubric, limited LLM supervision, and a lightweight classifier on frozen embeddings.
    \item An empirical comparison of this distillation step against an exhaustive LLM reference, retrieval, reranking, retrieval-guided LLM reading, and document-free parametric scoring, together with its computational scaling.
    \item Validation of the characteristics: persistence, what they add beyond style and sector descriptors, return and risk association under false-discovery control, and construct-validity checks against sensitivities to rates, oil, and event probabilities.
    \item Deployment lessons and governance controls: point-in-time panel construction, sparse-intent behavior, labeling-model sensitivity, an interim human review, and the safeguards before a generated characteristic is used.
\end{enumerate}

\section{SWELL}

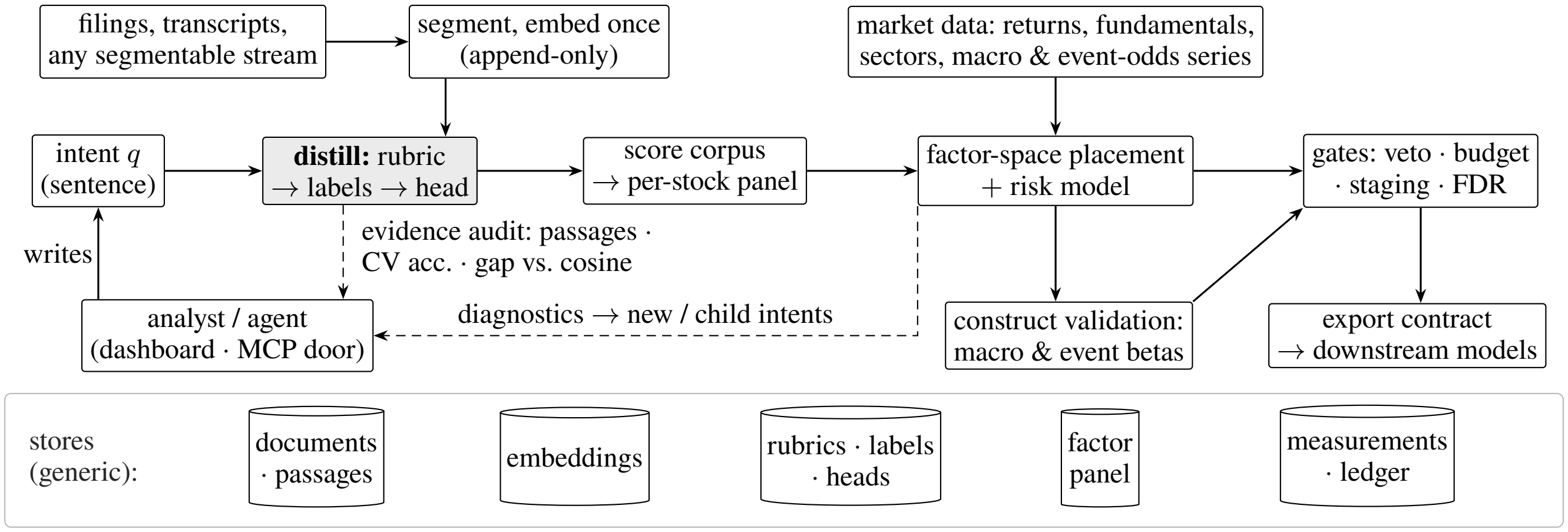
\begin{figure*}[t]
\centering
\begin{tikzpicture}[
  font=\small,
  box/.style={draw, rounded corners=1pt, align=center, inner sep=2.6pt, minimum height=6mm},
  db/.style={cylinder, shape border rotate=90, draw, aspect=0.07, align=center, inner xsep=2pt, inner ysep=5pt, minimum height=11mm},
  arr/.style={-{Stealth[length=1.6mm]}, semithick},
  fb/.style={-{Stealth[length=1.6mm]}, densely dashed}]
\node[box] (feed)   at (2.1,5.25)  {filings, transcripts,\\any segmentable stream};
\node[box] (ingest) at (6.1,5.25)  {segment, embed once\\(append-only)};
\node[box] (mkt)    at (11.9,5.25) {market data: returns, fundamentals,\\sectors, macro \& event-odds series};
\node[box] (intent)  at (1.15,3.8) {intent $q$\\(sentence)};
\node[box, fill=black!8] (distill) at (4.2,3.8) {\textbf{distill:} rubric\\$\to$ labels $\to$ head};
\node[box] (score)   at (7.85,3.8) {score corpus\\$\to$ per-stock panel};
\node[box] (place)   at (11.9,3.8) {factor-space placement\\$+$ risk model};
\node[box] (gov)     at (16.0,3.8) {gates: veto $\cdot$ budget\\$\cdot$ staging $\cdot$ FDR};
\node[box] (actor)  at (2.6,1.95)  {analyst / agent\\(dashboard $\cdot$ MCP door)};
\node[box] (extval) at (12.05,1.95) {construct validation:\\macro \& event betas};
\node[box] (export) at (15.85,1.95) {export contract\\$\to$ downstream models};
\draw[rounded corners=2pt, gray!55] (0.1,-0.2) rectangle (17.6,1.3);
\node[anchor=west, align=left, text=gray!30!black] at (0.25,0.55) {stores\\(generic):};
\node[db] (sdoc)  at (3.6,0.55)  {documents\\$\cdot$ passages};
\node[db] (semb)  at (6.5,0.55)  {embeddings};
\node[db] (smod)  at (9.6,0.55)  {rubrics $\cdot$ labels\\$\cdot$ heads};
\node[db] (span)  at (12.4,0.55) {factor\\panel};
\node[db] (sled)  at (15.4,0.55) {measurements\\$\cdot$ ledger};
\draw[arr] (feed) -- (ingest);
\draw[arr] ([xshift=-10.5mm]ingest.south) -- ([xshift=8.5mm]distill.north);
\draw[arr] (mkt) -- (place);
\draw[arr] (intent) -- (distill);
\draw[arr] (distill) -- (score);
\draw[arr] (score) -- (place);
\draw[arr] (place) -- (gov);
\draw[arr] (place.south) -- (place.south |- extval.north);
\draw[arr] (extval.north east) -- (gov.south west);
\draw[arr] (gov.south) -- (gov.south |- export.north);
\draw[arr] (actor.north -| intent) -- node[left, inner sep=1.5pt]{writes} (intent.south);
\draw[fb] ([xshift=-3mm]distill.south) -- ([xshift=-3mm]distill.south |- actor.north);
\node[anchor=north west, align=left, inner sep=1.5pt] at (4.05,3.3) {evidence audit: passages $\cdot$\\CV acc.\ $\cdot$ gap vs.\ cosine};
\draw[fb] (place.south west) |- node[above, pos=0.75, inner sep=2pt]{diagnostics $\to$ new / child intents} (actor.east);
\end{tikzpicture}
\caption{SWELL architecture. Inputs are a segmentable text stream and standard market data. The pipeline distills an intent into a classifier head, scores the corpus into a per-company panel, places the result against styles, sectors, returns, and the risk model, runs construct-validity checks against macroeconomic series and event-market odds, and applies promotion controls before export. State lives in five append-only, content-hashed, versioned stores. Dashed: the two feedback loops to the analyst.}
\label{fig:system}
\end{figure*}

SWELL turns an intent into a maintained characteristic in four steps. Given an intent $q$: (i) an LLM generates a six-level scoring rubric that operationalizes $q$, with a binary threshold at level~3 that defines the training target (definition in Appendix~B), shown to the analyst for approval, editable, and versioned; (ii) the LLM labels a few hundred passages under that rubric, model version locked, labels cached immutably as training supervision, not ground truth; (iii) a lightweight classification head is trained on frozen embeddings; (iv) every passage in the corpus is scored. A full build takes minutes on a small local machine (details in Appendix~F). The 67 intents in the pilot library span AI adoption, supply chains, capital returns, litigation, labor, and rates (Table~\ref{tab:library}).


Embedding similarity retrieves a query's topic and misses its condition: the nearest neighbors of the GenAI intent's query, ``evidence of generative AI adoption materially linked to business strategy'', are dominated by generic AI passages. Fine-tuning an encoder per intent would enforce the condition at a cost that recurs per intent. LDIC sits between the two.

Let $\mathbf{e}_q$ and $\mathbf{e}_p$ be the frozen, L2-normalized embeddings of the intent $q$ and passage $p$. LDIC scores the passage as
\[
s(p) = \sigma\!\left(\mathbf{w}^{\top}\big[\,|\mathbf{e}_q-\mathbf{e}_p|\,;\;\mathbf{e}_q\odot\mathbf{e}_p\,\big]+b\right),
\]
where $(\mathbf{w}, b)$ are the only fitted parameters, trained on the LLM labels. The absolute difference and product let the classifier learn intent-passage interactions that cosine similarity cannot represent; the frozen encoder keeps training to seconds and scoring to one matrix product.

A company's score, $F_c = |\mathcal{P}_c|^{-1}\sum_{p\in \mathcal{P}_c} s(p)$, averages $s(p)$ over the company's passages $\mathcal{P}_c$. It measures the prevalence and strength of passages satisfying the intent in the business, risk-factor, and MD\&A sections; the section the evidence comes from is itself a diagnostic (Interactive Intent Refinement), and whether the score corresponds to an economic exposure is the validation section's question.

A thresholded variant, the share of passages at or above level 3, serves only the reference evaluations; on sparse intents the continuous score agrees more closely with the graded reference. Three results support this design (Appendix~C). First, on a public retrieval benchmark, SciFact \citep{wadden2020scifact}, the head outperforms cosine similarity when the query is compositional. Second, across the 67 intents with at least five positive labels, company-grouped cross-validated AUROC averages 0.86 for the head against 0.76 for cosine similarity, with the head ahead on 61 (0.89 against 0.77 with passage-level folds); fusing 15 LLM-generated sub-queries per intent reaches 0.76, which points to the learned decision boundary as the source of the gain (see Appendix~C). The head outperforms cosine similarity from about 50 labels and plateaus near 150. Third, company-grouped AUROC and label prevalence are reported before use (Table~\ref{tab:library}), prevalence first because the majority class inflates accuracy on sparse intents. Further confounders (training-sample size, segmentation, section mix) remain to be examined as the library grows. Statistical measures are defined in Appendix~H.

\begin{table}[t]
\centering
\small
\begin{tabular}{@{}l@{\hspace{5pt}}c@{\hspace{5pt}}c@{\hspace{5pt}}c@{\hspace{5pt}}c@{\hspace{5pt}}r@{}}
\toprule
 & & AUROC & 12m & Resid. & IC \\
Intent & Prev. & (cos.) & $\rho$ & var. & $t$ \\
\midrule
Taiwan production & 0.15 & 0.90 (0.80) & 0.91 & 0.40 & 0.57 \\
Supply-chain concerns & 0.62 & 0.97 (0.91) & 0.89 & 0.51 & 1.29 \\
GenAI strategy & 0.31 & 0.84 (0.76) & 0.89 & 0.49 & $-0.46$ \\
Inflation margin press. & 0.24 & 0.90 (0.74) & 0.88 & 0.55 & 0.77 \\
Rate sensitivity & 0.68 & 0.98 (0.96) & 0.85 & 0.39 & 1.01 \\
Workforce quality & 0.43 & 0.94 (0.79) & 0.84 & 0.75 & $-3.36$ \\
Layoff discussion & 0.12 & 0.93 (0.79) & 0.76 & 0.58 & $-1.27$ \\
Government supplier & 0.21 & 0.94 (0.74) & 0.62 & 0.72 & $-0.42$ \\
Acquisition intent & 0.50 & 0.83 (0.81) & 0.52 & 0.66 & 0.38 \\
Buyback intent & 0.21 & 0.87 (0.71) & 0.50 & 0.63 & $-0.79$ \\
\bottomrule
\end{tabular}
\caption{A sample of the 67 pilot intents. Prev.: share of positive training labels. AUROC: company-grouped cross-validated AUROC of the head (cosine similarity in parentheses). 12m $\rho$: 12-month rank autocorrelation. Resid.\ var.: share of variance unexplained by styles plus sectors. IC $t$: $t$-statistic of the residualized IC; only workforce quality survives Benjamini-Hochberg correction at $q=0.10$ (see Appendix~E).}
\label{tab:library}
\end{table}

\paragraph{Interactive Intent Refinement}

Because a build takes minutes and a small labeling budget, intent design is iterative (Figure~\ref{fig:system}, dashed edges). The inner loop audits the top-ranked passages, the divergence between the head's ranking and plain similarity, which shows where the condition and not the topic drives the score, and the filing sections the evidence comes from, since evidence concentrated in an unexpected section is an early sign of a lexical proxy: cosine similarity's top passages sit in the risk-factor section on 12 of 15 reference intents (66\% against 33\% of the reference positives), the head's are closer to the positives' section mix on nine and farther on three (see Appendix~C). The outer loop generates candidate intents from the diagnostics: a prevalence trend that turns, two intents correlated at 0.9, a company whose score jumps after a filing. Some intents are informative before they become characteristics: \emph{tariff reshoring} (see Appendix~A) produced 7 positives in 300 labels; the theme is nearly absent from 2020 to 2025 filings.

\section{Pilot Deployment and Operational Controls}

The pilot corpus holds 189{,}393 passages from Items 1, 1A, and 7 (business, risk factors, MD\&A) of S\&P~500 annual filings, 2020 to 2025, 484 tickers, segmented and embedded once into an append-only, content-hashed cache; the ingestion path accepts quarterly filings and any segmentable text stream (Figure~\ref{fig:system}); results here are on annual filings. A daily job embeds new filings, scores them against every active intent, and re-exports a factor panel keyed by \texttt{(security, date)} to a fixed path, the only interface downstream models read.

\paragraph{Intent Lifecycle and Requirements}

An analyst, or an agent through the interface below, writes a sentence; the system returns the rubric for approval, labels the sample, trains the head, and shows a build report (prevalence, accuracy, top passages, divergence from similarity; see Appendix~D). Accepting it scores the corpus and places the characteristic: the share of its variance styles and sectors explain, its construct-validity checks, its residualized IC, and, after a year of history, its persistence. A characteristic enters the export only after a human promotes it; rebuilds are versioned.

Everything except labeling runs on a small local machine; embedding, the one heavy step, runs on a CPU or any local GPU (see Appendix~F). The only hosted dependency is the labeling budget for a new intent; agreement across the labeling models tested (Experiment~3) limits vendor lock-in, and open-weight models remain to be evaluated. For the analyst, the application offers per-intent rankings, prevalence trends, factor-space positions, company profiles across intents, library trends, and a corpus browser to audit the evidence (Appendix~D).

\begin{figure}[t]
\centering
\includegraphics[width=.72\columnwidth]{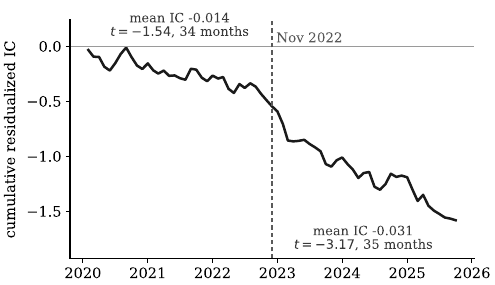}
\caption{Cumulative residualized IC of the workforce-quality characteristic, February 2020 to October 2025. Dashed line: November 2022, chosen after inspection. Labels: mean monthly IC and $t$-statistic in each window.}
\label{fig:wfpath}
\end{figure}

The deployment includes agentic exploration of the hypothesis space: an agent proposes, builds, and evaluates intents through one Model Context Protocol (MCP) interface with three commands, \texttt{propose}, \texttt{build}, \texttt{evaluate}, under the same budget and promotion controls as an analyst (Table~\ref{tab:controls} lists every control, what it guards against, and where it is measured). Its characteristics stay out of the export until a human promotes them, every build is recorded in a ledger, and it receives a fixed, versioned evaluation bundle, so it cannot select favorable statistics.
\paragraph{What the Pilot Surfaces}
One example illustrates the kind of finding the pilot produces. The intent \emph{workforce quality and retention} asks whether a company documents the quality and retention of its workforce with facts; it is common (43\% of training passages positive), three quarters of its variance lies outside styles and sectors, and it is the one characteristic whose residualized IC survives false-discovery correction, by a small margin (Table~\ref{tab:library}). Figure~\ref{fig:wfpath} shows the path: weakly negative through 2022, steadily negative afterwards. A credible reading is that companies documenting their workforce were repriced once generative AI changed expectations about labor: the sign and the post-2022 concentration hold with 25 GICS industry groups in place of the 11 sectors, while survival of the correction depends on the data vintage (see Appendix~E). The tool delivers the candidate and its checks; the reading is the analyst's to test.

\begin{table}[t]
\centering
\small
\begin{tabular}{@{}>{\raggedright\arraybackslash}p{2.45cm}>{\raggedright\arraybackslash}p{3.45cm}>{\raggedright\arraybackslash}p{1.6cm}@{}}
\toprule
Control & Guards against & Where \\
\midrule
Versioned rubric; locked labeler; immutable label cache & drifting intent semantics; silent model drift & build (App.~B) \\
\midrule
Fidelity vs.\ exhaustive reference, split-half reliability & classifier diverging from the reference & Exp.~1 \\
Cross-labeler transfer matrix & labeling-model dependence & Exp.~3 \\
Blind human audit & LLM judgment diverging from human & App.~G \\
\midrule
Style/sector $R^2$; library correlation & repackaging known exposures; redundant intents & validation \\
Residualized IC + false-discovery correction & spurious discoveries entering production & validation \\
Orthogonal validators: macro and event betas & a characteristic measuring other than its name suggests & validation \\
Budget; duplicate veto; staging; kill switch; fixed evaluation bundle; ledger & uncontrolled agent generation; selective reporting & agent interface \\
\bottomrule
\end{tabular}
\caption{The control surface: each control, what it guards against, and where it is measured.}
\label{tab:controls}
\end{table}

\section{Experiments}

\paragraph{Experiment 1: Fidelity to an exhaustive reference} The reference is the most expensive option: the labeling LLM reads every passage of a company's latest 10-K under the rubric, and the reference score is the share of passages at or above the threshold; it is an LLM reading (Experiment~3, human study). Sixteen intents span the prevalence range: four chosen at the outset (AI strategy, supply-chain concerns, interest-rate sensitivity, inventory build-up), four added under a pre-specified rule (oil reliance, Taiwan production, acquisition intent, workforce layoffs), and, eight more sampled from the low, middle, high  prevalence tercile (see Appendix~C); 60 companies each, sampled uniformly (${\sim}4{,}350$ passages per intent). Table~\ref{tab:char} shows the first eight. Each method is graded by the Spearman rank correlation $\rho$ of its company ranking with the reference, with bootstrap intervals over companies. The comparison methods (Table~\ref{tab:char}; protocols and costs in Appendix~C) are BM25, a keyword-overlap score, and cosine similarity of the frozen embeddings, both without labels; a cross-encoder reranker, zero-shot and fine-tuned on the head's labels; the same LLM on a budget of two passages per company, random or retrieved; document-free parametric scoring; and the split-half reference reliability, the correlation between reference scores from two random halves of each company's passages.

\begin{table*}[t]
\centering
\small
\begin{tabular}{lcccccccc}
\toprule
Method & AI strat. & Supply & Rates & Invent. & Oil & Taiwan & Acquis. & Layoffs \\
\midrule
Distilled (ours) & \textbf{0.71} & 0.82 & \textbf{0.76} & 0.47 & \textbf{0.82} & 0.43 & 0.44 & 0.30 \\
Cosine & 0.64 & 0.80 & 0.70 & 0.34 & 0.76 & 0.39 & 0.41 & 0.17 \\
BM25 & 0.40 & 0.75 & 0.67 & 0.43 & 0.32 & 0.25 & 0.14 & $-0.24$ \\
Cross-encoder & 0.35 & 0.57 & 0.53 & 0.44 & 0.80 & 0.40 & 0.56 & 0.15 \\
Cross-encoder, fine-tuned & 0.68 & \textbf{0.86} & 0.69 & \textbf{0.61} & \textbf{0.82} & 0.43 & \textbf{0.75} & \textbf{0.71} \\
LLM, 2 random/company & n/a & 0.10 & 0.12 & 0.22 & 0.43 & n/a & 0.33 & 0.30 \\
LLM, 2 retrieved/company & 0.34 & 0.62 & 0.44 & 0.45 & 0.54 & \textbf{0.46} & 0.51 & 0.59 \\
LLM, parametric & 0.48 & 0.68 & 0.50 & 0.41 & 0.48 & 0.31 & 0.28 & 0.25 \\
\midrule
Split-half reliability & 0.59 & 0.67 & 0.49 & 0.58 & 0.84 & 0.31 & 0.43 & 0.44 \\
\bottomrule
\end{tabular}
\caption{Fidelity: Spearman $\rho$ with the exhaustive LLM reference (eight intents, 60 companies each; CIs and costs in Appendix~C). Bold: best per intent. Split-half: the reference's internal consistency, not a ceiling. ``n/a'': constant scores. Retrieved: the two passages per company most similar to the intent, read independently. Fine-tuned: the reranker trained on the head's labels.}
\label{tab:char}
\end{table*}

Among BM25, cosine similarity, and the head, the methods with no per-refresh inference cost, the classifier is the closest approximation of the reference on all eight intents (Table~\ref{tab:char}), at $\rho=0.30$ to $0.82$. The three lowest values (0.30 to 0.47) are the intents where under 2\% of reference passages clear the threshold (workforce layoffs, Taiwan production, inventory build-up). Its paired difference from cosine similarity, pooled across intents, is $+0.07$ $[+0.02, +0.11]$, and $+0.10$ $[+0.07, +0.13]$ with the reference extended to 180 companies per intent; it exceeds the raw split-half reliability on five of eight intents and the Spearman-Brown corrected value on two (Appendix~C). The eight further intents replicate the ordering at lower levels: the head is first among the no-recurring-cost methods on seven of eight, with a paired difference from cosine similarity of $+0.16$ $[+0.08, +0.23]$, at $\rho$ of 0.31 to 0.55 where the reference's own reliability is also lower (Appendix~C). The zero-shot cross-encoder trails the classifier on seven intents; fine-tuned on the head's labels it is ahead on four, tied on two, behind on two, at about four orders of magnitude more compute per intent (Appendix~C). Two LLM reads per company on the passages cosine similarity retrieves, read independently of the reference, exceed the classifier on three intents (Taiwan production, acquisition intent, workforce layoffs) and trail it by 0.02 to 0.37 on five; the head is the better retriever for those reads wherever both are defined, and the reads recur at every refresh where the head reads nothing after build (Appendix~C). Both alternatives gain most on sparse intents, where one positive passage separates companies and the head's mean probability blurs it. At library scale (Appendix~C), exhaustive reading would recur at about 2.7M passage reads per year for 67 intents, retrieval-guided reading at about 70k, against 25k labeling reads to date, incurred once.

\paragraph{Experiment 2: Parametric scoring}\cite{jha2024chatgpt} recovers a signal but trails the classifier on all eight intents, by 0.04 to 0.34; on the eight additional intents it is ahead on two, quantum computing and luxury goods, where its association with company size is largest. That association is the difference: given the reference score, parametric scores still track size at 0.38 on the AI intent against 0.09 for the classifier (0.20 against 0.01 on workforce layoffs), consistent with recall of prominent companies (Appendix~C). Look-ahead contamination, which disclosure-grounded scores avoid by construction, was not measured.

\paragraph{Experiment 3: Sensitivity to the labeling model} If another labeler produced a different characteristic, it would be a property of the labeler, not of the disclosure. Four labeling models from two providers labeled the same passages on four intents (Appendix~C). A head trained on one model's labels reaches AUROC 0.83 to 0.94 against another model's labels, and the four heads' company rankings have median pairwise $\rho=0.88$, with wider dispersion where positives are sparse (Appendix~C). Since the labelers transfer to one another, a labeler whose training cutoff predates the evaluation window becomes an option, one more way to keep look-ahead out of the labels.

\paragraph{Experiment 4: Persistence} Risk-model descriptors require persistence, which news sentiment lacks. Measured across a filing boundary (rank correlation between scores 12 months apart; Table~\ref{tab:library}), the median over 40 evaluable characteristics is 0.79. Persistence is necessary for risk-model use, not evidence of a stable economic characteristic.

\section{Characteristic Validation}

\paragraph{Incremental Variation} 

\begin{figure}[t]
\centering
\includegraphics[width=\columnwidth]{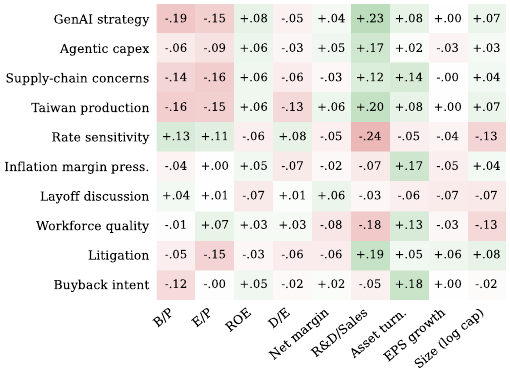}
\caption{Cross-sectional association between disclosure-derived characteristics and conventional equity descriptors: Spearman correlation averaged over ten monthly cross-sections; pale red negative, pale green positive, signed value in every cell. No entry exceeds 0.24 in magnitude.}
\label{fig:stylecorr}
\end{figure}

Scores are carried forward monthly onto the same $(\mathrm{security},\mathrm{month})$ grid as every structured factor. The first question at every build is how much of the characteristic conventional descriptors explain: each is regressed, cross-section by cross-section, on the risk model's style factors plus GICS sector membership. The residual share is a median of 55\% (range 26 to 81\%), and correlations with individual fundamentals (Figure~\ref{fig:stylecorr}) do not exceed 0.24 in magnitude. The signed correlations are the characteristic's profile in factor terms and a check against its name: rate sensitivity correlates positively with book-to-price, earnings yield, and leverage and negatively with R\&D intensity and size. Residual variation is incremental variation, not evidence that it is informative, since noise is also unexplained.

\paragraph{Return and Risk Association}

The \emph{information coefficient} (IC) is the rank correlation between the characteristic this month and next month's returns; the residualized version first removes from both what the standard factors explain. Across 64 characteristics with panel history (69 months, 2020 to 2025), 8 reach nominal $p<0.05$ where about 3 would by chance, and one survives Benjamini-Hochberg correction at $q=0.10$, by a small margin and only when the return is residualized as well as the characteristic: workforce quality (What the Pilot Surfaces; Appendix~E). For risk, 1{,}680 tests of subsequent volatility give 91 nominal hits at $p<0.05$ against 84 expected, and none survives correction. The intents were written in 2025 and 2026 with knowledge of the period, so none of these ICs is an out-of-sample claim; the deliverable is the factory and its discipline, which let a team search for the characteristic that matters at a given time. The promotion gate is moving to a false-discovery budget over the ledger of all tests run.

\paragraph{External Construct Validation}

Text-side agreement, with the exhaustive reference, another labeler, or a human, cannot establish that a characteristic corresponds to the economic concept its name suggests: \emph{interest-rate sensitivity} could track the length of a risk-factor section, and every text-side test would pass. SWELL therefore integrates checks on independent data that enter nowhere in labeling, training, or scoring: prices, macroeconomic series, and event probabilities; which series a deployment wires in is an implementation choice. Per stock, the sensitivity (beta) of daily returns to the named series is estimated with a market control and compared across the text score, both sides sector-demeaned. Companies with higher rate-sensitivity scores have larger absolute betas to daily yield changes, and higher oil-reliance scores larger absolute betas to oil returns (sector-demeaned Spearman 0.17 and 0.13, $p\le 0.005$; quintile profiles in Appendix~C). Over the 11-month Taiwan-invasion market, Taiwan-production scores are associated with the absolute beta to invasion odds (0.13 demeaned, $p=0.003$; supply-chain concerns 0.08, $p=0.07$), and rate-sensitivity scores with negative betas to recession odds (signed $-0.16$). Three of the six markets show such associations (Path to Deployment). The same test on conventional descriptors, and the sensitivity of these associations to embedding, training sample, and design choices, have not been run. The scores are company means over all 2020 to 2025 filings; a point-in-time version using only the latest filing before each window keeps every sign and six of the eight significant associations (Appendix~C). The 22 market-intent pairs, matched to the intents that name each market's risk, are judged as the return tests are: under Benjamini-Hochberg correction at $q=0.10$ over the 25 macro and event pairs, six survive, the four above, energy need on the June-2025 Iran market, and an unexpected negative association between military-servicing disclosure and the 2024 Taiwan market, which we do not interpret (Appendix~C).

\paragraph{Interim Human Validation}

An audit view exposes the LLM labels to a domain expert who can rewrite the intent or reallocate the budget. The formal check is a blind study in progress at submission: two annotators score 374 blinded passages spanning 22 intents and 221 companies (Appendix~G). On the 107 labels completed, the classifier's top-ranked passages are judged relevant more often than cosine similarity's (0.64 against 0.48), its pick is preferred in 20 of 33 decided comparisons, and no passage it scored at or below 0.35 was judged relevant. None reaches $p<0.05$ at this sample size, and the study validates passage relevance, not company scores.

\section{Path to Deployment}


Our pilot deployment surfaced several practical challenges that ultimately shaped our governance architecture. We outline failure modes encountered during the pilot.

\paragraph{Point-in-Time on Every Front} A characteristic is only usable if nothing in it knows the future, and that must hold at every stage, not only in the return test. Labeling and scoring see one passage at a time under a rubric, so no model memory of later events enters a score; the reference reads and the validation panels are pinned to the filings available at the snapshot date; scores enter the panel from the filing month, are carried forward on the monthly grid, and never reach back; and maintenance follows the same rule, since a daily job scores only newly arrived filings and a rebuilt head re-scores history under a new version, never in place (Appendix~F). Care was taken at every merge, returns joined on the next period start, an assertion that no matched return precedes its measurement date, sector labels from the corrected resolver; even so, several market indicators act as filters on the way to promotion, and each is a surface for look-ahead. Full deployment requires a stricter audit of every join and every series vintage than this pilot has run.

\paragraph{The Fragility of Sparse Intents} Scarce positive labels are behind every weak result: the lowest fidelity to the reference (intents with under 2\% reference positives), the weakest labeler agreement, the widest dispersion across scoring versions. The build report therefore shows prevalence before accuracy, and the continuous score is used: on the three sparsest intents it correlates with the graded reference at 0.66, 0.62, 0.45 against 0.47, 0.43, 0.30 with the thresholded one (Appendix~C).

\paragraph{Uninformative Prediction Markets} Three of the six prediction markets give no estimable sensitivity (one 56-day market, two whose odds barely moved) and are reported as non-binding, not re-windowed; a non-binding market is either uninformative or a sign of a misspecified intent, and the test alone cannot tell which.

\paragraph{The Multiple Testing Challenge} Multiplicity extends beyond the final library: intent revisions and automated hypothesis generation create an adaptive sequence of tests. The deployment records every test in a ledger and enforces promotion controls; error control under adaptive generation remains open.

\paragraph{Intent Creation and Refinement as Feedback} One path to deployment is the analyst's own use of the tool to create and refine intents. Each build records what the analyst did with the evidence: the rubric edits, the passages judged on or off the condition, the reallocated labeling budget, and whether the characteristic was accepted, rewritten, or retired. This record is the feedback that will parametrize the agentic part, from the prompts that draft rubrics to the promotion thresholds; today it is collected, not yet used for tuning.

\section{Conclusion}

We presented SWELL, a pilot application from a natural-language intent to a maintained, point-in-time company characteristic. A classifier distilled from a few hundred LLM labels is the closest approximation among no-recurring-cost methods to an exhaustive LLM reference on 15 of 16 intents ($\rho=0.30$ to $0.82$, median 0.46) and exceeds cosine similarity on 61 of 67 evaluable production intents under company-grouped cross-validation; the alternatives that match or exceed it on sparse intents, a fine-tuned reranker and retrieval-guided reads, carry a recurring cost. The characteristics are persistent, keep about half of their variance outside style and sector descriptors, and are associated with independently estimated market sensitivities where their names predict one. One return effect and no risk effect survives false-discovery correction.

Limitations: the reference is an LLM reading, not human ground truth; the human study is interim and passage-level; results cover one universe and document type; sparse intents are the weak point; external validation covers a minority of the library; error control under adaptive generation is open.

LLMs make semantically specific textual characteristics cheap without document-wide inference at each refresh, and thereby multiply the hypotheses examined; validation and statistical governance are therefore part of the design.

\section*{Ethical Statement}
Only public filings are processed, and every characteristic remains behind human promotion. The results are one team's pilot on one universe and period; they guarantee nothing about future returns, and the false-discovery controls limit, but do not remove, the risk of spurious findings.

\bibliography{gandouet}

\clearpage
\appendix

\section{A. The Intent Library}

The 67 intents in the pilot library are the sample on which the method's strengths and failure points are characterized; adding an intent costs one labeling budget, and growth of the library beyond this sample is not studied here. Table~\ref{tab:library} in the main text shows a sample of the scored ones, and Table~\ref{tab:intents} gives the analyst's query and the rubric's threshold condition for the intents read exhaustively in Experiment~1. Six intents built while writing this paper have no persistence yet, but their build reports already characterize them: tariff reshoring response (cross-validated accuracy 0.96, 7 positives in 300 training passages: the theme is nearly absent from 2020 to 2025 annual disclosure, which is itself the analyst-facing finding), early-stage litigation (0.86, 35 positives), rising-risk disclosure (0.83, 53), critical-area headwinds (0.81, 211), strategic competition analysis (0.72), and pending new-product results (0.71); the harder compositional intents price themselves in lower accuracy.
CV accuracy and persistence measure different things and disagree informatively: GenAI strategy is hard to classify (0.69) yet persistent (0.89), because the companies for which it is true keep saying it. Currency sensitivity's 0.98 is a warning, not a score: majority-class accuracy on 3 positives in 243 labels, the degenerate case the prevalence report exists to flag.

\begin{table*}[t]
\centering
\scriptsize
\setlength{\tabcolsep}{4pt}
\renewcommand{\arraystretch}{1.05}
\begin{tabular}{@{}>{\raggedright\arraybackslash}p{2.4cm}>{\raggedright\arraybackslash}p{7.2cm}>{\raggedright\arraybackslash}p{7.2cm}@{}}
\toprule
Intent & Analyst's query (spelling corrected) & Rubric threshold condition (level 3, condensed) \\
\midrule
AI strategy & Evidence of generative AI adoption materially linked to business strategy & AI materially linked to strategy: a concrete product, partnership, or investment \\
Supply chain & supply chain concerns & specific supply-chain risks, disruptions, or vulnerabilities identified, beyond boilerplate \\
Rate sensitivity & Sensitive to interest rate changes & an explicit statement of how rate changes affect earnings, cash flows, debt costs, or risk \\
Inventory & Is building up its inventory & a specific statement or figure showing inventory levels rising \\
Oil reliance & Is relying on oil & explicit dependence on oil for operations, revenue, or supply \\
Taiwan production & Has production lines based in Taiwan & a clear statement that the company has production lines in Taiwan \\
Acquisition & Companies that are thinking about acquiring other companies. & explicit intent, plans, or ongoing evaluation of acquisition opportunities \\
Layoffs & Is thinking about laying off some of its workforce & a specific statement that layoffs are being considered or planned \\
Helium & Dependence on helium in the supply chain & an explicit statement of reliance on, or risk from, helium supply \\
Industry-leading size & Is a very big company leading its industry, with the most customers or among the top of its category & explicit ranking, market share, or customer-base comparison establishing leadership \\
Quantum computing & Is tied to the quantum computing development or would benefit from increase impact of this type of computation. & involvement in quantum computing development, or an explicit statement of benefit from it \\
Margin vulnerability & Being vulnerable to margin challenges & named causes of margin pressure: cost increases, pricing constraints, or competitive factors \\
Luxury goods & Is consuming and selling luxury items & products explicitly labeled luxury, luxury brands named, or luxury market positioning \\
Divestiture & Is thinking about selling a part of its business or closing a factory. & a named unit or factory under consideration, or concrete plans to sell or close \\
Cybersecurity & Has reported increase of cyberattack and/or is working toward increasing the security of their system against this threat. & a quantified increase in attacks or a named security initiative \\
Workforce quality & Talks about the high quality of its workforce and retention, using convincing facts. & workforce quality or retention supported by concrete data, metrics, or examples \\
Customer concentration & A single customer accounts for more than 10\% of the company's revenue, disclosed with a figure (customer concentration), not a generic statement that the company depends on a small number of customers. & a single customer above 10\% of revenue, with the figure disclosed \\
\bottomrule
\end{tabular}
\caption{The intents read exhaustively in Experiment~1 and the customer-concentration check: the sentence the analyst typed (spelling corrected, wording kept) and the condition the generated rubric sets at level 3, the binary threshold, condensed from the rubric text. The rubric turns the sentence into the definition the labels, the head, the reference read, and the human audit share (Appendix~B).}
\label{tab:intents}
\end{table*}

\section{B. An Intent's Rubric}

The generated rubric for \texttt{genai\_strategy\_material} (``evidence of generative AI adoption materially linked to business strategy''), verbatim except for formatting:

\begin{quote}\small
Score each passage 0 to 5:
\textbf{0}: No mention of AI/GenAI in strategic context.
\textbf{1}: Generic AI mention without strategic substance (boilerplate, risk disclaimer only).
\textbf{2}: AI discussed strategically but no material link (aspirational, no resource commitment).
\textbf{3}: AI materially linked to strategy (concrete product, partnership, or investment).
\textbf{4}: Quantified GenAI strategic impact (revenue, users, cost, headcount metrics).
\textbf{5}: GenAI as core strategic transformation driver (business model shift).
Binary threshold: 3. The rubric instructs the labeler to distinguish boilerplate (``AI may pose risks to our business,'' scores 0 to 1) from aspiration (``we intend to leverage AI,'' score 2) from material commitment (``we integrated GenAI into our product suite, generating \$2B in new revenue,'' scores 3 to 5).
\end{quote}

The rubric is the intent's operational definition: it is what the LLM labels under, what the classifier inherits, what the exhaustive reference read uses, and what a human auditor reads first. It has value of its own: it is a written, versioned definition of the characteristic that an analyst can read, contest, and edit before any label is spent, and it lets two intents be compared by their definitions as well as by their scores. Table~\ref{tab:intents} shows how far a rubric's threshold condition sharpens the sentence the analyst typed.

\section{C. Experiment Details}
\label{app:experiments}

\paragraph{Data sources} Filings: SEC EDGAR (10-K/10-Q, sections Item 1, 1A, 7). Daily equity prices: Yahoo Finance closes for the S\&P~500 constituents. Macro series: FRED, Federal Reserve Bank of St.\ Louis (10-year Treasury constant maturity DGS10; WTI spot DCOILWTICO)\footnote{\url{https://fred.stlouisfed.org}}. Event probabilities: Polymarket public price-history API\footnote{\url{https://polymarket.com}}, resolved markets only, volumes reported per market below. Public retrieval benchmark: SciFact \citep{wadden2020scifact}, in the BEIR harness \citep{thakur2021beir}.

\paragraph{Why an exhaustive reference and a rank correlation} The head replaces one behavior, the LLM reading every passage under the rubric, so the first test asks how closely a head trained on a small sample reproduces that reading. Human ground truth at that scale does not exist; the reference's own reliability is measured instead (split-half, below) and its dependence on the labeling model is tested in Experiment~3. Methods are compared at company level by Spearman $\rho$ because a company ranking is what the product delivers and the methods' scores live on different scales (probabilities, similarities, keyword scores, shares of reads); intervals are percentile bootstraps over companies because companies are the sampling unit.

\paragraph{Sampling and labeling} Sixteen intents: four chosen at the outset, four added under a rule fixed before any call was made (two intents carrying the market-based checks, two spanning label prevalence), and eight drawn after the first eight were analyzed, one tercile of training-label prevalence at a time, uniformly within the tercile, rejecting any intent whose company scores correlate above 0.8 with one already drawn (three rejected). The draw rule exists because the first eight were chosen by hand and could be suspected of selection; drawing by tercile also spreads the third batch over the prevalence range that drives fidelity. Every reference read uses the filings available through December 2025, pinned in the pipeline, because the corpus is appended by the daily refresh and a company's latest 10-K would otherwise change between runs. Per intent: 60 companies drawn uniformly from the corpus, a size set by the reference's cost per intent; each company's most recent 10-K; all its passages labeled by GPT-4.1-mini under the intent's rubric in batches of 5 (${\sim}4{,}350$ passages, 870 calls per intent), cached immutably. Reference score: share of passages scoring $\geq 3$, the quantity the rubric's binary threshold defines. A secondary graded target (mean of the 0 to 5 scores) checks robustness to the threshold, since on sparse intents one passage crossing it moves a company's rank.

\paragraph{Methods compared in Experiment 1} Each baseline removes one ingredient of the head so that the result says what that ingredient buys. Distilled classifier: mean head probability over the company's passages; no LLM calls at refresh, the training labels spent once at build time. Cosine and BM25: mean embedding similarity, and mean keyword score, between intent and passages; zero labels (what the query alone buys). Cross-encoder: a 568M-parameter pretrained cross-encoder reads every intent-passage pair jointly; zero LLM calls but a full neural pass per passage per intent (a stronger model, still without labels); the fine-tuned arm trains the same reranker on the head's labels (equal supervision, so the remaining difference is architecture and cost). LLM, two random passages per company: the labeling budget spent directly on randomly sampled passages (120 reads; direct scoring instead of training). LLM, two retrieved passages per company: the same budget spent on the two passages with the highest cosine similarity to the intent, each read independently (protocol below; retrieval instead of training). LLM, parametric: the model sees the intent, its rubric, and the company name, and estimates the exposure with no documents; one call per company. Split-half reference reliability: companies scored from a random half of their passages and correlated against the other half.

\paragraph{Confidence intervals} Percentile bootstrap over companies, 2{,}000 resamples, identical for every method so that intervals are comparable across rows. Companies are resampled with their passages kept intact because the company is the sampling unit of the reference (60 drawn from the universe) and a company's passages are not independent draws. The percentile interval is used because $\rho$ is bounded and its sampling distribution is skewed near the bounds, where a normal approximation can exceed 1. The resample count and seed are shared across methods so that a difference between two rows is not an artifact of resampling noise; the paired comparison below removes the shared company-sampling noise as well.

\paragraph{Per-method marginal cost per intent} Distilled, cosine, and BM25: zero LLM calls (the distilled head spent its training reads once at build time). Cross-encoder: zero LLM calls but one 568M-parameter forward pass per passage per intent, plus one fine-tuning run per intent (8 to 35 CPU-minutes) for the fine-tuned arm. Two passages per company, random or retrieved: 120 reads per refresh here, about 1{,}000 for the full universe. Parametric: 60 calls per refresh. Exhaustive reference: ${\sim}4{,}350$ reads per refresh.

\begin{figure}[h]
\centering
\includegraphics[width=.78\columnwidth]{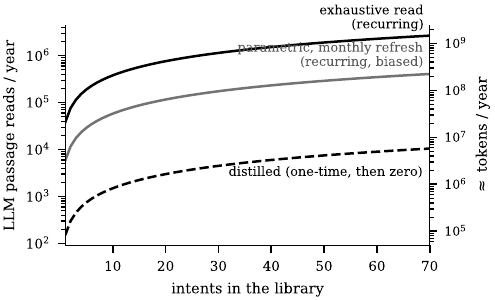}
\caption{Scaling economics: LLM passage reads (left) and approximate tokens (right) per year to maintain $n$ intents. Exhaustive reading and parametric refresh recur; distillation is a one-time labeling budget per intent. Linear extrapolation to 10{,}000 intents, the scale the workflow is meant to reach: 380M exhaustive reads per year, 58M parametric calls per year, and 1.5M labeling reads once.}
\label{fig:compute}
\end{figure}

\paragraph{Paired distilled-versus-cosine comparison} The comparison is paired because both methods are evaluated on the same companies, so the unpaired intervals of Table~\ref{tab:char} overstate the uncertainty of a difference. Per intent, the paired bootstrap difference in $\rho$ (5{,}000 resamples, both methods evaluated on the same resampled companies) is $+0.06$ $[-0.10, +0.24]$, $+0.03$ $[-0.03, +0.09]$, $+0.06$ $[-0.01, +0.14]$, $+0.13$ $[-0.01, +0.26]$, $+0.05$ $[-0.05, +0.17]$, $+0.04$ $[-0.05, +0.12]$, $+0.03$ $[-0.10, +0.17]$, $+0.13$ $[-0.06, +0.32]$ in the order of Table~\ref{tab:char}: positive on all eight intents, individually not significant at $p<0.05$ (on Taiwan production, whose reference has five companies with a positive passage, the 30 resamples with a constant reference are dropped). Pooling the eight intents (mean of per-intent paired differences per resample) gives $+0.066$ $[+0.022, +0.109]$, $P(\Delta>0)=0.998$; the original four alone give $+0.068$ $[+0.009, +0.127]$.

\paragraph{Company overlap between training and reference sets} This split is the leakage check: if the head's advantage came from company-specific vocabulary in its training passages, it would concentrate on companies present in training. Training passages and reference passages coincide for 0 to 16 of the 4{,}350 reference passages per intent, but 9 to 39 of the 60 reference companies contributed at least one training passage (from any filing year). Splitting the reference companies accordingly, the distilled-minus-cosine difference in $\rho$ averages $+0.02$ on companies present in training and $+0.10$ on companies absent from it, so the advantage is not carried by company vocabulary learned from the training sample. Absolute fidelity is lower on the absent subset for some intents (reliance on oil 0.60 against 0.87), with cosine similarity falling in step, which indicates harder subsets and no leakage.

\paragraph{Split-half versus full-length reliability} Split-half reliability is reported because no method can be expected to agree with the reference more than the reference agrees with itself. The split-half reliability row of Table~\ref{tab:char} is the raw split-half correlation, which understates the reliability of the \emph{full} read because each half uses half the evidence. The Spearman-Brown correction $2r/(1+r)$ estimates full-length reliability at 0.74, 0.80, 0.65, 0.74, 0.91, 0.47, 0.60, 0.61. The distilled classifier exceeds this corrected reliability on supply-chain concerns and interest-rate sensitivity only; it is 0.03 below on AI strategy and 0.04 below on Taiwan production, and further below on the other four.

\paragraph{Primary-target CIs for Table~\ref{tab:char}} Table~\ref{tab:charci} gives the 95\% percentile-bootstrap intervals of every row of Table~\ref{tab:char} and the share of reference passages at or above the threshold.

\begin{table}[h]
\centering
\scriptsize
\setlength{\tabcolsep}{2pt}
\resizebox{\columnwidth}{!}{%
\begin{tabular}{lcccccccc}
\toprule
Method & AI strat. & Supply & Rates & Invent. & Oil & Taiwan & Acquis. & Layoffs \\
\midrule
Distilled & [0.54, 0.83] & [0.71, 0.88] & [0.62, 0.85] & [0.20, 0.67] & [0.70, 0.89] & [0.21, 0.59] & [0.17, 0.66] & [0.05, 0.51] \\
Cosine & [0.44, 0.80] & [0.67, 0.87] & [0.55, 0.81] & [0.06, 0.57] & [0.63, 0.86] & [0.19, 0.55] & [0.15, 0.64] & [$-0.09$, 0.40] \\
BM25 & [0.13, 0.61] & [0.57, 0.86] & [0.47, 0.81] & [0.16, 0.66] & [0.03, 0.55] & [0.05, 0.42] & [$-0.13$, 0.38] & [$-0.46$, $-0.01$] \\
Cross-encoder & [0.10, 0.57] & [0.34, 0.73] & [0.26, 0.71] & [0.18, 0.64] & [0.71, 0.86] & [0.17, 0.57] & [0.31, 0.74] & [$-0.10$, 0.40] \\
Parametric & [0.24, 0.67] & [0.52, 0.78] & [0.26, 0.69] & [0.19, 0.63] & [0.24, 0.68] & [$-0.08$, 0.60] & [0.09, 0.44] & [$-0.01$, 0.49] \\
Split-half reliability & [0.31, 0.80] & [0.45, 0.82] & [0.25, 0.67] & [0.35, 0.78] & [0.71, 0.92] & [$-0.06$, 0.81] & [0.22, 0.62] & [0.18, 0.67] \\
\midrule
Reference positives (\%) & 2.7 & 16.9 & 12.2 & 1.7 & 5.0 & 0.2 & 5.5 & 1.3 \\
\bottomrule
\end{tabular}}
\caption{Percentile-bootstrap 95\% intervals for the primary target of Table~\ref{tab:char} (eight intents, 60 companies each, 2{,}000 resamples), and the share of reference passages at or above the rubric threshold.}
\label{tab:charci}
\end{table}

\paragraph{Reference extended to 180 companies} To narrow the intervals, 120 further companies per intent were drawn uniformly from the remaining universe with a seed fixed in advance, and their latest 10-K was read exhaustively under the same protocol (about 8{,}450 further passages per intent, 12{,}797 in all), keeping the original 60 companies' labels unchanged. On 180 companies the distilled head reaches $\rho=$ 0.61, 0.84, 0.71, 0.42, 0.74, 0.38, 0.47, 0.37 (table order; cosine 0.53, 0.74, 0.53, 0.25, 0.68, 0.34, 0.47, 0.21; BM25 0.41, 0.79, 0.69, 0.25, 0.26, 0.19, $-0.02$, $-0.12$; split-half 0.57, 0.66, 0.52, 0.30, 0.78, 0.32, 0.28, 0.42): ahead of cosine similarity on seven intents and within 0.01 on acquisition intent, ahead of BM25 on all eight, and above the raw split-half reliability on six. The average confidence-interval width falls from 0.34 to 0.20; the pooled paired difference from cosine similarity is $+0.10$ $[+0.07, +0.13]$ over the 180 companies and $+0.11$ $[+0.07, +0.15]$ over the 120 added. Point estimates move by up to 0.10 in either direction (AI strategy 0.71 to 0.61, workforce layoffs 0.30 to 0.37), within the 60-company intervals. Table~\ref{tab:char} keeps the 60-company values because the cross-encoder, retrieved-read, and parametric arms were run at that size.

\paragraph{Eight additional intents} Table~\ref{tab:char2} gives the no-recurring-cost methods, the zero-shot cross-encoder, the random two-read baseline, parametric scoring, and the split-half reliability on the eight intents drawn after the first eight were analyzed (the fine-tuned reranker and the retrieved reads were not run on them). The ordering replicates: the head is first on seven of eight (tied with cosine similarity on quantum computing, whose reference has two positive passages), with a pooled paired difference of $+0.16$ $[+0.08, +0.23]$ from cosine similarity and $+0.33$ $[+0.20, +0.45]$ from BM25, and it exceeds the raw split-half reliability on three. Levels are lower than on the first eight (0.31 to 0.55 against 0.30 to 0.82), and so is the reference's own reliability (mean split-half 0.33 against 0.54). Helium supply dependence has no passage at the threshold among 4{,}350 (26 at level 1, 17 at level 2), so it is a prevalence finding and every thresholded $\rho$ is undefined; on the graded target the head is last there (0.08 against 0.28 for cosine similarity and 0.36 for BM25). On cybersecurity threat and workforce quality the split-half reliability is near zero (0.05 and $-0.09$): nine in ten companies have at least one positive passage but the mean share is 3 to 4\%, so each half holds about one positive and the halves disagree; the head nevertheless tracks the full reference at 0.55 on both (0.52 and 0.53 after partialling out the passage count), consistent with it measuring the intensity of the relevant language and not the rare threshold events. The zero-shot cross-encoder trails the head on all seven intents where both are defined (0.02 to 0.35 against 0.31 to 0.55) and on the graded target on seven of eight, ahead only on helium (0.25 against 0.08). Parametric scoring is ahead of the head on two of the seven defined intents, quantum computing (0.42 against 0.31) and luxury goods (0.67 against 0.44), and behind on five; its partial size association given the reference is largest on exactly those two (0.43 and 0.36, against $-0.16$ and $-0.19$ for the head; parametric 0.22, 0.22, 0.43, $-0.02$, 0.36, $-0.22$, 0.17, 0.23 in table order, head 0.01, $-0.09$, $-0.16$, 0.19, $-0.19$, $-0.05$, $-0.01$, $-0.29$), consistent with the model recalling which well-known companies belong to a theme; graded target 0.04, 0.02, 0.47, 0.22, 0.49, 0.32, 0.40, 0.37. Graded target, head: 0.08, 0.46, 0.55, 0.42, 0.66, 0.50, 0.64, 0.54; cross-encoder: 0.25, 0.15, 0.52, 0.13, 0.65, 0.25, 0.21, 0.49; split-half: 0.47, 0.39, 0.28, 0.56, 0.84, 0.50, 0.38, 0.16. Over all sixteen intents the head is first among the no-recurring-cost methods on 15 (median $\rho$ 0.46), with a pooled paired difference from cosine similarity of $+0.11$ $[+0.07, +0.15]$.

\begin{table}[h]
\centering
\scriptsize
\setlength{\tabcolsep}{2.5pt}
\resizebox{\columnwidth}{!}{%
\begin{tabular}{lcccccccc}
\toprule
Method & Helium & Ind.\ size & Quantum & Margin & Luxury & Divest. & Cyber & Workf.\ q. \\
\midrule
Distilled (ours) & n/a & 0.38 & 0.31 & \textbf{0.36} & 0.44 & \textbf{0.46} & \textbf{0.55} & \textbf{0.55} \\
Cosine & n/a & 0.18 & 0.31 & $-0.11$ & 0.33 & 0.34 & 0.40 & 0.53 \\
BM25 & n/a & 0.01 & 0.04 & 0.18 & 0.15 & $-0.19$ & 0.22 & 0.35 \\
Cross-encoder & n/a & 0.02 & 0.27 & 0.07 & 0.20 & 0.18 & 0.21 & 0.35 \\
LLM, 2 random/company & n/a & \textbf{0.40} & n/a & 0.03 & n/a & 0.33 & 0.26 & $-0.02$ \\
LLM, parametric & n/a & $-0.00$ & \textbf{0.42} & 0.20 & \textbf{0.67} & 0.26 & 0.44 & 0.07 \\
Split-half reliability & n/a & 0.19 & n/a & 0.48 & 0.69 & 0.64 & 0.05 & $-0.09$ \\
\bottomrule
\end{tabular}}
\caption{Eight additional intents (60 companies each): Spearman $\rho$ with the exhaustive reference. Bold: best per intent. ``n/a'': constant scores or no positive passage. Prevalence (share of reference passages at or above the threshold), table order: 0.000, 0.070, 0.001, 0.290, 0.009, 0.047, 0.040, 0.029.}
\label{tab:char2}
\end{table}

\begin{figure*}[t]
\centering
\includegraphics[width=\textwidth]{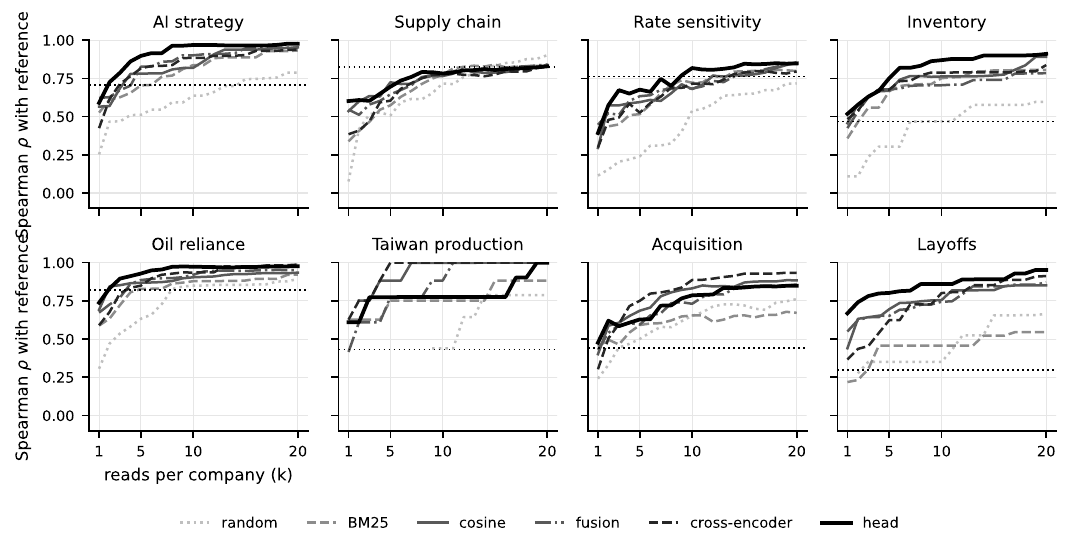}
\caption{Retrieval-guided reading: Spearman $\rho$ with the exhaustive reference when each company is scored from the cached reference labels of its $k$ top-ranked passages, for six rankers. Dotted horizontal line: the head alone, its mean probability with no reads. A retrieval-guided score is only as reliable as the retriever's recall: a company's exposure is recovered only if its positive passages rank within the top $k$, so on sparse intents the curves are irregular and undefined at small $k$ (Taiwan production), and each company is scored on a grid of $k+1$ values, with no continuous spectrum, until $k$ is large.}
\label{fig:retrcurves}
\end{figure*}

\paragraph{Why the random two-passage baseline degenerates} The baseline is kept because it is the cheapest way to spend the labeling budget on direct scoring and shows what a random allocation of reads buys. Two random reads per company (120 in total) is all the budget buys. For low-prevalence intents most companies then have an estimated exposure of exactly zero, the score vector is nearly constant, and rank correlation is undefined (AI strategy, Taiwan production) or near zero (0.10 and 0.12 on supply chain and rates). On the graded secondary target it recovers 0.19 to 0.46. A larger retrieved read, say the top 30 passages per company by cosine similarity, is the natural objection; Figure~\ref{fig:retrcurves} traces that curve to $k=20$. At 30 reads per company the budget is 1{,}800 reads per intent for the 60 reference companies and about 15{,}000 for the universe, several times to a hundred times the head's one-time training set, and it recurs at every refresh; the same reads would also serve as training labels for a head, which spends them once.

\paragraph{Retrieval-guided reading} The natural alternative to training a head is to let retrieval choose which passages the LLM reads: for each company, the $k$ passages most similar to the intent are read under the rubric and the company is scored from those reads. The company score is the share of the read passages at or above the threshold; the retriever itself has no decision boundary, the top $k$ are read whatever their score. Two versions are reported. Because the exhaustive reference already labeled every passage of each reference company's latest 10-K, the first looks up the cached reference labels of the retrieved passages, at zero cost but sharing the reference's label noise. The second reads each retrieved passage independently, one passage per call and not in a batch of five (the top ten by cosine similarity and the top ten by the head for every reference company, 743 to 973 passages per intent, 6{,}959 reads); the independent read agrees with the cached label on 79 to 99\% of passages (quadratic-weighted $\kappa$ 0.53 to 0.87) and is positive less often on every intent, so it is the stricter labeler and the fair estimate of what a deployment reading $k$ passages would obtain. Table~\ref{tab:rtr} gives both. With cached labels the cosine-guided read at two per company trails the head on AI strategy, supply-chain concerns, and rate sensitivity and exceeds it elsewhere, and at ten reads exceeds it on six of eight intents; with independent reads it exceeds the head on Taiwan production, acquisition intent, and workforce layoffs at two reads (0.46, 0.51, 0.59 against 0.43, 0.44, 0.30) and on those three plus inventory build-up at ten, and trails it on the other intents by 0.02 to 0.37 at two reads (AI strategy 0.34 against 0.71). Ranking the passages by the head's own probability instead of cosine similarity is better on five of eight intents at $k=2$ and six at $k=10$ with cached labels, and with independent reads on all seven intents where both are defined at $k=2$ and five of eight at $k=10$ (two tied), so the head is the better retriever when reads are affordable, which follows from its passage-level ranking: against the reference labels its AUROC exceeds cosine's on seven of eight intents (0.82 to 0.93 against 0.73 to 0.84), and, normalized by what two reads can recover, it finds 0.25 to 0.82 of each company's positive passages against 0.25 to 0.72 for cosine; on Taiwan production, whose reference has six positive passages in five companies, $\rho$ is undefined at $k=1$ because no positive passage ranks first and near 1 once those companies are found. Figure~\ref{fig:retrcurves} traces $\rho$ against $k$ for six rankers with cached labels: the head is the best or joint-best retriever on six of eight intents over the whole range, the cross-encoder overtakes it on acquisition intent beyond five reads and on Taiwan production, and random reads need 10 to 20 per company to reach what head-guided reads give at 2 to 5. Imputing the head's probability for the unread passages does not help: on sparse intents the imputed score falls far below the read-only score (workforce layoffs 0.55 against 0.86 at ten reads), because the probabilities of the unread passages drown the few labels. An earlier passage-level version on a 1{,}354-passage corpus with 88 LLM-positive passages found the same ordering of costs: 80\% recall of the positives cost 60 reads for the head (its training set), 133 for cosine-guided reading, and 211 for reading passages in corpus order. Route: reference label store $\to$ cosine or head ranking within each company $\to$ top-$k$ label lookup or independent read $\to$ Spearman against the full reference.

\begin{table}[h]
\centering
\scriptsize
\setlength{\tabcolsep}{3pt}
\resizebox{\columnwidth}{!}{%
\begin{tabular}{lcccccccc}
\toprule
 & \multicolumn{4}{c}{cosine-guided} & \multicolumn{4}{c}{head-guided} \\
\cmidrule(lr){2-5}\cmidrule(lr){6-9}
 & \multicolumn{2}{c}{cached} & \multicolumn{2}{c}{independent} & \multicolumn{2}{c}{cached} & \multicolumn{2}{c}{independent} \\
Intent & $k{=}2$ & 10 & $k{=}2$ & 10 & $k{=}2$ & 10 & $k{=}2$ & 10 \\
\midrule
AI strategy & 0.57 & 0.82 & 0.34 & 0.49 & 0.72 & 0.97 & 0.40 & 0.55 \\
Supply chain & 0.60 & 0.77 & 0.62 & 0.79 & 0.61 & 0.78 & 0.70 & 0.81 \\
Rate sensitivity & 0.57 & 0.68 & 0.44 & 0.54 & 0.57 & 0.82 & 0.48 & 0.65 \\
Inventory & 0.58 & 0.76 & 0.45 & 0.62 & 0.58 & 0.87 & 0.50 & 0.62 \\
Oil reliance & 0.84 & 0.90 & 0.54 & 0.64 & 0.83 & 0.97 & 0.64 & 0.72 \\
Taiwan production & 0.75 & 1.00 & 0.46 & 0.46 & 0.61 & 0.77 & n/a & 0.46 \\
Acquisition & 0.59 & 0.83 & 0.51 & 0.79 & 0.62 & 0.79 & 0.53 & 0.78 \\
Layoffs & 0.63 & 0.76 & 0.59 & 0.76 & 0.74 & 0.86 & 0.68 & 0.79 \\
\bottomrule
\end{tabular}}
\caption{Retrieval-guided reading: Spearman $\rho$ with the exhaustive reference when each company is scored from its $k$ passages ranked highest by cosine similarity to the intent or by the distilled head, with the passages' cached reference labels or with an independent single-passage read. ``n/a'': no read passage positive. The head alone (Table~\ref{tab:char}): 0.71, 0.82, 0.76, 0.47, 0.82, 0.43, 0.44, 0.30.}
\label{tab:rtr}
\end{table}

\paragraph{Aggregation of head probabilities} The head's disadvantage on sparse intents comes partly from its mean probability blurring a few positives, so sharper aggregations were tried on the same reference: the share of passages above 0.5 instead of the mean raises $\rho$ on acquisition intent (0.66 against 0.44) and workforce layoffs (0.61 against 0.30) but lowers it on the other six (AI strategy 0.41 against 0.71, rate sensitivity 0.48 against 0.76), and top-$m$ means or the maximum do no better. No single rule dominates, so production keeps the mean and no per-intent choice is made. The head's probabilities are conservative: the share above 0.5 is below the reference positive rate on every intent. The pattern separates two kinds of intent: for an exposure that a filing discusses at length (rates, oil, supply chain), prevalence is the right quantity and the mean estimates it; for a fact a company either has or has not (an acquisition, a plant in Taiwan), the reference count is near-binary and a document-level aggregation matches it better.

\paragraph{A further intent as a check on the retriever claim} Customer concentration above 10\% of revenue was read exhaustively under the same protocol after the eight-intent result, to see whether the head's retriever advantage extends to an intent it learned poorly. The reference is sparse (0.85\% of passages at the threshold; 25 of 60 companies with any positive passage) and the head, trained on 150 labels, reaches $\rho=0.17$ alone (cosine 0.03, BM25 0.03, two random reads 0.25, split-half 0.26; graded target 0.26); sharper aggregations of its probabilities raise it only to 0.25 (maximum) and 0.32 (share above 0.5). With cached labels the head is the better retriever at every $k$ (0.56, 0.61, 0.71, 0.90 against 0.48, 0.57, 0.73, 0.84 for cosine at $k=1, 2, 10, 20$); with independent reads (998 passages; binary agreement with the cached label 0.99, $\kappa=0.73$) cosine is ahead by 0.03 at $k=2$ (0.48 against 0.45) and by 0.06 at $k=10$ (0.58 against 0.52), inside intervals of about $\pm0.2$. Both retrievers put the relevant passages at the top; the score the head returns without reads fails because its mean over about 70 passages blurs the one or two positives, the aggregation problem above. The retriever comparison is therefore not resolvable at this budget on an intent with 1\% prevalence, and the main-text claim is scoped to the eight intents on which it was measured.

\paragraph{Corpus coverage and where the evidence sits} The 484 tickers are the S\&P~500 constituents of a single late-2025 list whose filings parsed and embedded; companies that left the index during 2020 to 2025 are absent, a survivorship caveat that bears on the return and risk tests, while the fidelity experiments score every method on the same companies and are unaffected. The corpus holds Items 1, 1A, and 7 of each 10-K (25, 35, and 40\% of passages); Items 2 (properties), 3 (legal proceedings), 7A (market risk), and 8 (financial statements and notes) are excluded, so intents whose mandated disclosure lives there are measured from incidental mentions in the three items: a customer above 10\% of revenue is disclosed in the notes, plant locations in Item 2, hedging in Item 7A. The training sample is the top passages by cosine similarity to the intent plus random passages, with no stratification by section or company, so it inherits cosine's section pull: 58\% of training passages are risk factors on average. Table~\ref{tab:sections} gives, per reference intent, the section mix of the reference positives and of the two passages per company ranked highest by cosine similarity and by the head. Cosine similarity's top passages sit in the risk-factor section on 12 of the 15 paper intents with a positive (66\% on average against 33\% of the positives), because risk-factor boilerplate shares the topic of the query without meeting the condition. The head's top passages are closer to the positives' section mix on nine intents (AI strategy and industry-leading size into the business description, inventory build-up and workforce layoffs into MD\&A), tied on three, and farther on three (Taiwan production, acquisition intent, luxury goods) as well as on customer concentration, where the head is itself drawn to risk-factor boilerplate (geopolitical risk, dependence on a few customers) while the positives sit in the business description; these are the intents with the weakest retrieval. Two consequences are planned and not tested here: a per-section quota in the training sample, and the small excluded items (2, 3, 7A, about 7\% more text) added to the corpus, with the notes evaluated separately because they would dilute the mean-probability score of every exposure intent.

\begin{table}[h]
\centering
\scriptsize
\setlength{\tabcolsep}{3pt}
\resizebox{\columnwidth}{!}{%
\begin{tabular}{lrccc}
\toprule
 & & \multicolumn{3}{c}{share in Business / Risk Factors / MD\&A} \\
\cmidrule(lr){3-5}
Intent & Pos. & Reference positives & Cosine top-2 & Head top-2 \\
\midrule
AI strategy & 96 & .49 / .23 / .28 & .16 / .73 / .11 & .57 / .32 / .11 \\
Supply chain & 720 & .19 / .58 / .22 & .02 / .97 / .01 & .02 / .97 / .01 \\
Rate sensitivity & 548 & .10 / .36 / .54 & .02 / .75 / .23 & .02 / .62 / .35 \\
Inventory & 68 & .25 / .15 / .60 & .10 / .49 / .41 & .07 / .15 / .78 \\
Oil reliance & 236 & .36 / .41 / .23 & .05 / .84 / .11 & .19 / .44 / .37 \\
Taiwan production & 6 & .67 / .33 / .00 & .59 / .32 / .09 & .18 / .82 / .00 \\
Acquisition & 249 & .20 / .36 / .44 & .13 / .63 / .23 & .07 / .79 / .14 \\
Layoffs & 53 & .06 / .21 / .74 & .09 / .82 / .09 & .17 / .26 / .57 \\
Helium & 0 & n/a & .12 / .83 / .05 & .21 / .74 / .05 \\
Industry-leading size & 291 & .64 / .05 / .31 & .35 / .58 / .07 & .84 / .00 / .16 \\
Quantum computing & 2 & .50 / .50 / .00 & .10 / .83 / .07 & .46 / .46 / .08 \\
Margin vulnerability & 1239 & .15 / .54 / .32 & .03 / .88 / .09 & .04 / .87 / .09 \\
Luxury goods & 41 & .59 / .02 / .39 & .15 / .62 / .23 & .16 / .78 / .06 \\
Divestiture & 207 & .24 / .20 / .56 & .06 / .69 / .25 & .13 / .67 / .20 \\
Cybersecurity & 162 & .11 / .83 / .06 & .02 / .98 / .01 & .04 / .95 / .01 \\
Workforce quality & 117 & .84 / .09 / .07 & .72 / .22 / .05 & .95 / .00 / .05 \\
Customer concentration & 37 & .51 / .38 / .11 & .28 / .27 / .46 & .08 / .83 / .08 \\
\bottomrule
\end{tabular}}
\caption{Where the evidence sits: section shares (Business, Risk Factors, MD\&A) of the reference passages at or above the threshold (Pos.: their count among about 4{,}350), and of the two passages per company ranked highest by cosine similarity and by the head, on the sixteen reference intents and the customer-concentration check. Corpus shares: .25 / .35 / .40.}
\label{tab:sections}
\end{table}

\paragraph{Secondary target (graded mean)} The distilled classifier is first on six of eight intents (cosine similarity is 0.02 higher on Taiwan production, the cross-encoder 0.04 higher on acquisition intent); distilled: 0.77, 0.84, 0.80, 0.66, 0.84, 0.62, 0.50, 0.45; split-half reliability: 0.72, 0.77, 0.62, 0.80, 0.83, 0.67, 0.59, 0.49; parametric: 0.72, 0.71, 0.50, 0.64, 0.49, 0.43, 0.24, 0.25; cross-encoder: 0.48, 0.52, 0.61, 0.60, 0.76, 0.55, 0.54, 0.24.

\paragraph{Parametric protocol and size bias} Rating a named company from memory is the alternative an analyst would try first; its known weaknesses are look-ahead contamination and better coverage of prominent firms, so the test measures fidelity to the reference and, separately, the association with company size given the reference score, which the partial correlation isolates. One call per company: the model receives the intent, the full rubric, the company name and ticker, is told no documents are provided, and returns a 0 to 100 estimate of the share of the company's latest 10-K that would clear the rubric threshold (temperature 0, same model as the reference). Size bias is the partial Spearman correlation between a method's scores and log float market capitalization, controlling for the reference score, per intent: parametric 0.38, 0.15, 0.11, 0.02, 0.08, 0.19, 0.06, 0.20; distilled 0.09, 0.39, 0.15, 0.08, 0.24, 0.21, 0.12, 0.01. The parametric association exceeds the classifier's on the AI intent and on workforce layoffs; the distilled 0.39 on supply chain and 0.24 on oil reflect that large multinationals disclose more on those themes at a given reference level. The parametric scores of the original four intents were recomputed after a company-name resolution fix (about one company in ten had been queried under the name of a foreign security sharing its ticker); the corrected values replace earlier ones that were lower by 0.02 to 0.17.

\paragraph{Cross-encoder protocol} The cross-encoder arm uses \texttt{bge-reranker-v2-m3} (568M parameters), the standard strong reranker for this embedding family, run locally on CPU. Every reference-labeled passage is scored jointly against the intent's source query (truncation at 512 tokens); the company score is the mean sigmoid of the logits, mirroring the distilled head's mean probability. Compute framing: the cross-encoder spends no LLM calls but one full forward pass per (intent, passage) pair; because it conditions on the query, nothing is amortized across intents, so at library scale it re-reads the entire corpus once per intent per refresh, where the frozen-embedding methods reuse one cached embedding pass for every intent; scoring the 4{,}350 reference passages of one intent took 37 to 49 minutes of CPU time, against under a minute for the head. The comparison is unequal in the other direction on supervision: the cross-encoder is used zero-shot while the head is trained on 150 to 600 LLM labels, so it shows that a zero-shot reranker does not recover the rubric's condition, not that the head beats the best model trainable from the same labels. The fine-tuned arm closes that gap: the same reranker is fine-tuned per intent on the head's training set (150 to 642 labeled passages; the 0 to 16 passages that overlap the reference set are excluded; 2 epochs, batch 8, learning rate $2\times10^{-5}$, 10\% warm-up, 384-token truncation, seed 42, CPU) and scored on the 4{,}350 reference passages with the same mean-sigmoid aggregation. Thresholded $\rho$ in table order: 0.68 [0.51, 0.81], 0.86 [0.75, 0.93], 0.69 [0.46, 0.84], 0.61 [0.37, 0.79], 0.82 [0.72, 0.89], 0.43 [0.22, 0.59], 0.75 [0.59, 0.86], 0.71 [0.55, 0.82]; graded target: 0.88, 0.90, 0.73, 0.73, 0.79, 0.69, 0.74, 0.59; passage-level AUROC against the reference labels 0.86 to 0.98. Against the head it is ahead on four intents (supply-chain concerns, inventory build-up, acquisition intent, workforce layoffs), tied on two (oil reliance, Taiwan production), and behind on two (AI strategy, rate sensitivity); on the graded target it is ahead on six. Cost per intent: 8 to 35 minutes to fine-tune and 26 to 30 minutes to score the 4{,}350 passages on CPU, against 0.04 to 0.16 s and 0.01 to 0.03 s for the head on cached embeddings (the embedding pass, shared by all intents, excluded); scoring the full 189{,}393-passage corpus would take about 19 CPU-hours per intent per refresh. With equal supervision the reranker is at least as faithful on six of eight intents, so the head's advantage is cost and coverage, not architecture.

\paragraph{Library-wide head evaluation} For each of the 67 intents, the latest head is refit inside 5-fold cross-validation on its own LLM-labeled passages (150 to 600 per intent) and compared with cosine to the intent embedding on the same folds; three intents with fewer than five positives are excluded. Folds are grouped by company because a head can learn company-specific vocabulary from one training passage and be credited for it on another passage of the same filer; the passage-level estimate is reported as the upper bound. The principal estimate groups folds by company (stratified group $k$-fold with ticker as the group; group $k$-fold where a stratified split leaves a single-class fold, 9 intents): mean AUROC 0.86 against 0.76 (medians 0.87 and 0.77), the head ahead on 61 of 67, mean margin $+0.10$, Wilcoxon $p<10^{-9}$. Passage-level stratified folds give 0.89 against 0.77 with the head ahead on all 67; the head loses 0.03 on average when companies are held out while cosine similarity, which has no training set, moves by 0.005. The largest drops are intents whose positives come from two or three filers (helium dependency, 9 positives from 3 companies, falls from 0.90 to 0.40; ammonia dependency, 74 positives from 2 companies, from 0.95 to 0.78). Restricted to the 57 intents with at least 20 positives, grouped AUROC is 0.88 against 0.78, ahead on 54. Route: label store $\to$ pair features on the embedding store $\to$ cross-validated head versus cosine.

\paragraph{Multi-query fusion under the same protocol} Query phrasing is the cheapest thing to vary, so the head is also compared with query-only fusion: 15 sub-queries per intent generated by the labeling model (temperature 0.7, cached), embedded with the same encoder, and combined per passage by mean cosine, max cosine, or reciprocal-rank fusion ($k=60$) over the labeled pool, evaluated on the same company-grouped test folds (fusion needs no training, so the folds only define the evaluation set). Mean AUROC over the 67 intents: head 0.86, single-query cosine 0.76, fusion 0.76 (mean), 0.75 (max), 0.76 (RRF); fusion beats the single query on 30 of 67 intents and the head beats every fusion variant on 63. The four intents where fusion is ahead of the head are three with 17 or fewer positives (helium dependency, tariff reshoring, aluminium price dependency) and one where the two sit within 0.03 (margin vulnerability). Route: intent text $\to$ sub-queries $\to$ sub-query embeddings $\to$ per-passage fusion scores $\to$ the same grouped folds.

\begin{table}[h]
\centering
\footnotesize
\setlength{\tabcolsep}{4pt}
\resizebox{\columnwidth}{!}{%
\begin{tabular}{lccc}
\toprule
Evaluation & LDIC & Cosine & BM25 \\
\midrule
Public benchmark, nDCG@10 & \textbf{0.78} & 0.73 & 0.56 \\
SEC AUROC, 67 intents (grouped CV) & \textbf{0.86} & 0.76 & \\
\bottomrule
\end{tabular}}
\caption{The head against its alternatives. Row 1: SciFact \citep{wadden2020scifact}. Row 2: company-grouped cross-validated AUROC averaged over the 67 production intents with at least five positives; the head leads on 61 (passage-level folds: 0.89 against 0.77, ahead on all 67).}
\label{tab:ldic}
\end{table}

\paragraph{Labeler robustness protocol} If another labeler produced a different characteristic, the characteristic would be a property of the labeler and not of the disclosure; the matrix below tests that directly. Four labeling models (GPT-4.1-mini, GPT-5-mini, Gemini 2.5 Flash, Gemini 2.5 Flash-Lite) each labeled the same 300 passages per intent on four intents chosen for semantic diversity (AI strategy, climate capital reallocation, M\&A operational integration, regulatory business impact). The train/evaluate matrix trains one head per (intent, labeler) and evaluates it against every labeler's binary labels; the sensitivity study bootstraps AUROC (1{,}000 resamples) with a leave-one-out consensus as pseudo-ground-truth where no independent evaluation set exists. Off-diagonal AUROC by intent (mean): 0.92 (AI strategy), 0.83 (climate), 0.94 (M\&A), 0.89 (regulatory).

\paragraph{Persistence} Persistence is measured because a risk-model descriptor must be stable between rebalances, and a filing-to-filing measure is the strictest version available on annual disclosure. For each factor and each month $t$ on the carried-forward monthly panel, the Spearman correlation of exposures at $t$ and $t+12$ over companies present at both dates (minimum 50); Table~\ref{tab:library} reports the median over 58 windows per factor. Factors younger than the panel or with degenerate cross-sections are excluded (40 evaluable). The 12-month horizon crosses a filing boundary for every company, so this is disclosure-to-disclosure stability, not mechanical within-year constancy.

\begin{figure}[h]
\centering
\includegraphics[width=.95\columnwidth]{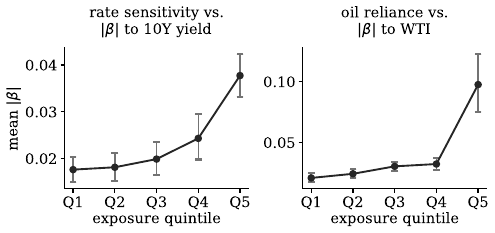}
\caption{Macro validation: mean absolute market-controlled beta by text-exposure quintile, with bootstrap 95\% CIs. Left: rate-sensitivity exposure against the beta to daily 10-year yield changes. Right: oil-reliance exposure against the beta to daily WTI returns.}
\label{fig:macroval}
\end{figure}

\paragraph{Macro validation protocol} The macro series are those the intents name: a rate-sensitivity score that is what it claims should predict a larger return sensitivity to yield changes whatever its sign, so absolute betas are the primary test and signed betas secondary; sector demeaning is applied because sectors both write about rates and load on them, and a raw correlation would otherwise credit sector membership. For each stock, daily returns 2020 to 2026 are regressed on an equal-weight market return plus one macro series: the daily change in the 10-year Treasury yield (FRED DGS10, percentage points) or the daily WTI return (FRED DCOILWTICO, negative-price days dropped, returns clipped at $\pm 20\%$); minimum 400 observations, 483 matched companies. The text side is the company's mean classifier probability over all its passages ($\geq 10$ passages). Spearman between exposure and the absolute macro beta: rate sensitivity 0.29 (0.17 sector-demeaned, $p=0.0001$), oil reliance 0.38 (0.13, $p=0.005$), energy need against oil 0.30 (0.09, $p=0.049$); raw correlations all $p<0.001$. Sector labels come from the corrected security resolver (Appendix~F). Top-versus-bottom exposure-quintile spreads in absolute beta (bootstrap 95\% CI): 0.020 [0.014, 0.025] against a median of 0.018 for rates; 0.077 [0.050, 0.105] against 0.027 for oil. Signed-beta correlations are 0.08 to 0.11. The same scores also localize within the filing: rate sensitivity draws its top-decile passages from MD\&A and risk factors (share lift 1.26 and 1.30 versus the corpus, business description depleted at 0.16), while energy need draws from the business description (lift 1.39); an intent finds its section without being told. Route: score store $\to$ ticker exposures (mean probability, $\geq 10$ passages); FRED series $\to$ daily changes; daily return store $\to$ market-controlled OLS betas; exposures against $|\beta|$ (Figure~\ref{fig:macroval}).

\paragraph{Point-in-time version of the market checks} The checks above use each company's mean score over all 2020 to 2025 filings, which includes filings that postdate part of each window; the point-in-time version removes that look-ahead. A point-in-time version uses only the most recent filing with at least ten passages before each calendar year (macro betas re-estimated within the year, 2021 to 2025, minimum 150 trading days) or before each market's first price date (event betas as above). Because the corpus holds one 10-K per company-year, the filing used is on average 285 to 343 days old at the start of the window (46 days for the strike market). Sector-demeaned Spearman, static then point-in-time: rates 0.17 then 0.11 (pooled over 2{,}214 company-years, $p<10^{-4}$; positive in all five years); oil 0.13 then 0.05 ($p=0.01$; positive in four of five years); energy need 0.09 then 0.08 ($p=0.0001$); Taiwan production on the 2025 invasion market 0.13 then 0.15 ($p=0.002$); supply-chain concerns 0.08 then 0.06 ($p=0.17$); energy need on the June-2025 Iran market 0.13 then 0.11 ($p=0.02$); Middle-East supply dependency 0.09 then 0.07 ($p=0.12$); recession odds against rate sensitivity, signed, $-0.16$ then $-0.14$ ($p=0.002$). All seven non-binding pairs remain non-binding. Route: score store $\to$ latest filing before the window $\to$ the same beta pipelines.

\begin{figure}[h]
\centering
\includegraphics[width=.9\columnwidth]{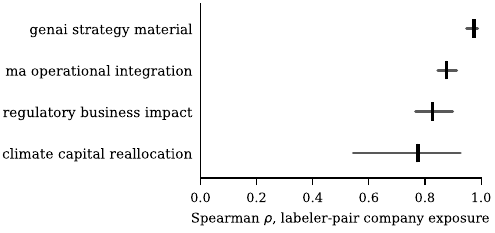}
\caption{Factor stability across scoring versions: minimum, median, and maximum pairwise Spearman correlation of company exposures across four labeler-trained heads, per intent.}
\label{fig:versioncorr}
\end{figure}

\paragraph{Scoring-version stability} One head per labeler per intent (four labelers, four intents, identical features and seed) scores the full corpus; company exposures are then correlated pairwise across versions. Median pairwise Spearman by intent: GenAI strategy 0.97 (min 0.95), M\&A integration 0.88, regulatory impact 0.83, climate reallocation 0.78 with min 0.54, the sparsest of the four intents (11 to 23 positives per 300 labels depending on the labeler); pooled median 0.88 over 24 pairs, 484 companies each. For the deployed GenAI intent, freshly retrained heads correlate with the production factor at ${\sim}0.90$, inside the labeler-to-labeler range: rebuilding from scratch costs about as much agreement as switching labeling vendors. Route: cached labels per labeler $\to$ one head each on the frozen embedding store $\to$ full-corpus scores $\to$ ticker exposures $\to$ pairwise rank correlation (Figure~\ref{fig:versioncorr}).

\begin{figure}[h]
\centering
\includegraphics[width=.95\columnwidth]{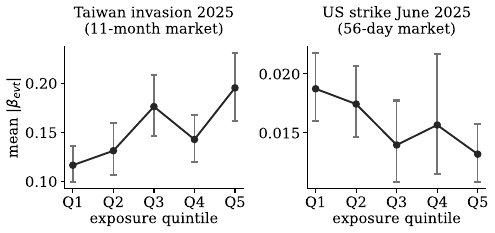}
\caption{Event-risk binding: mean absolute event beta by text-exposure quintile, with bootstrap 95\% CIs. Left: Taiwan-production exposure against betas to the 11-month invasion market (binds). Right: oil-reliance exposure against betas to the 56-day June-2025 strike market (too short to estimate; no binding).}
\label{fig:eventrisk}
\end{figure}

\paragraph{Event-risk protocol (prediction markets)} Event markets are used because they supply a daily probability for a named risk that no macro series covers (a Taiwan invasion, a change of leadership in Iran), and the test asks whether the companies that write about the risk are those whose returns move with its odds. Six resolved Polymarket markets (volumes \$5.7M to \$29.9M) supply daily event probabilities; per stock, daily returns are regressed on the equal-weight market plus the daily probability change over the market's life (minimum 50 to 60 overlapping days; 483 to 484 matched companies), 22 market-intent pairs in all. Three markets bind on the intents that name them. Over the 11-month 2025 Taiwan-invasion market, Taiwan-production exposure is associated with the absolute event beta at sector-demeaned Spearman 0.13 ($p=0.003$) and supply-chain concerns at 0.08 ($p=0.07$), with top-versus-bottom quintile spreads whose bootstrap CIs exclude zero; the seven-month Iran-leadership market (deadline June 2025) binds energy need (0.13, $p=0.005$) and Middle-East supply-chain dependency (0.09, $p=0.04$); and rising recession odds move rate-sensitive names down (signed $\rho=-0.16$, $p=0.0006$), the economically expected direction. Three do not. The 56-day June-2025 strike market yields betas dominated by idiosyncratic movers, and its raw correlation collapses under sector demeaning; the 2024 Taiwan market, whose odds never left the 0 to 0.2 band, and the calendar-2025 Iran-leadership market show no positive demeaned correlation above 0.07, although the 2024 market carries a negative association with military-servicing disclosure ($-0.12$, $p=0.012$) that we do not interpret. Months of trading are necessary for an estimable sensitivity, not sufficient (Figure~\ref{fig:eventrisk}).

\paragraph{False-discovery control over the market checks} The 22 event pairs and the three macro pairs form one family of 25 pre-matched tests, judged by false-discovery control because they were all run and reporting only the binding ones would be selective; each is judged by its sector-demeaned Spearman $p$-value except the recession pair, whose pre-specified test is signed. Benjamini-Hochberg at $q=0.10$ retains six: rate sensitivity against yields ($p=0.0001$), rate sensitivity against recession odds (0.0006), Taiwan production against the 2025 invasion market (0.003), energy need against the June-2025 Iran market (0.005), oil reliance against WTI (0.005), and military-servicing products against the 2024 Taiwan market (0.012, negative). Middle-East supply-chain dependency (0.044), oil reliance on the Iran market (0.045), energy need against WTI (0.049), and supply-chain concerns on the 2025 Taiwan market (0.075) do not survive. Over the 22 event pairs alone, four survive with the signed recession test and three with absolute tests throughout. Route: Polymarket daily price history $\to$ probability changes $\to$ the same market-controlled beta pipeline as the macro test.

\section{D. Application Views}

\begin{table}[h]
\centering
\footnotesize
\resizebox{\columnwidth}{!}{
\begin{tabular}{lccc}
\toprule
Intent & Exposure & Univ.\ pct. & Sector pct. \\
\midrule
Taiwan production exposure & 0.35 & 99 & 91 \\
GenAI strategy (material) & 0.38 & 96 & 80 \\
Workforce quality and retention & 0.25 & 96 & 99 \\
Buyback increase intent & 0.21 & 5 & 6 \\
Government supplier potential & 0.24 & 3 & 3 \\
\bottomrule
\end{tabular}
}
\caption{The company profile view for Texas Instruments: mean classifier probability per intent (score) with its percentile across the S\&P~500 and within the company's sector (Information Technology).}
\label{tab:profile}
\end{table}

\begin{figure*}[p]
\centering
\setlength{\fboxsep}{0pt}
\fcolorbox{black!30}{white}{\includegraphics[width=.8\textwidth]{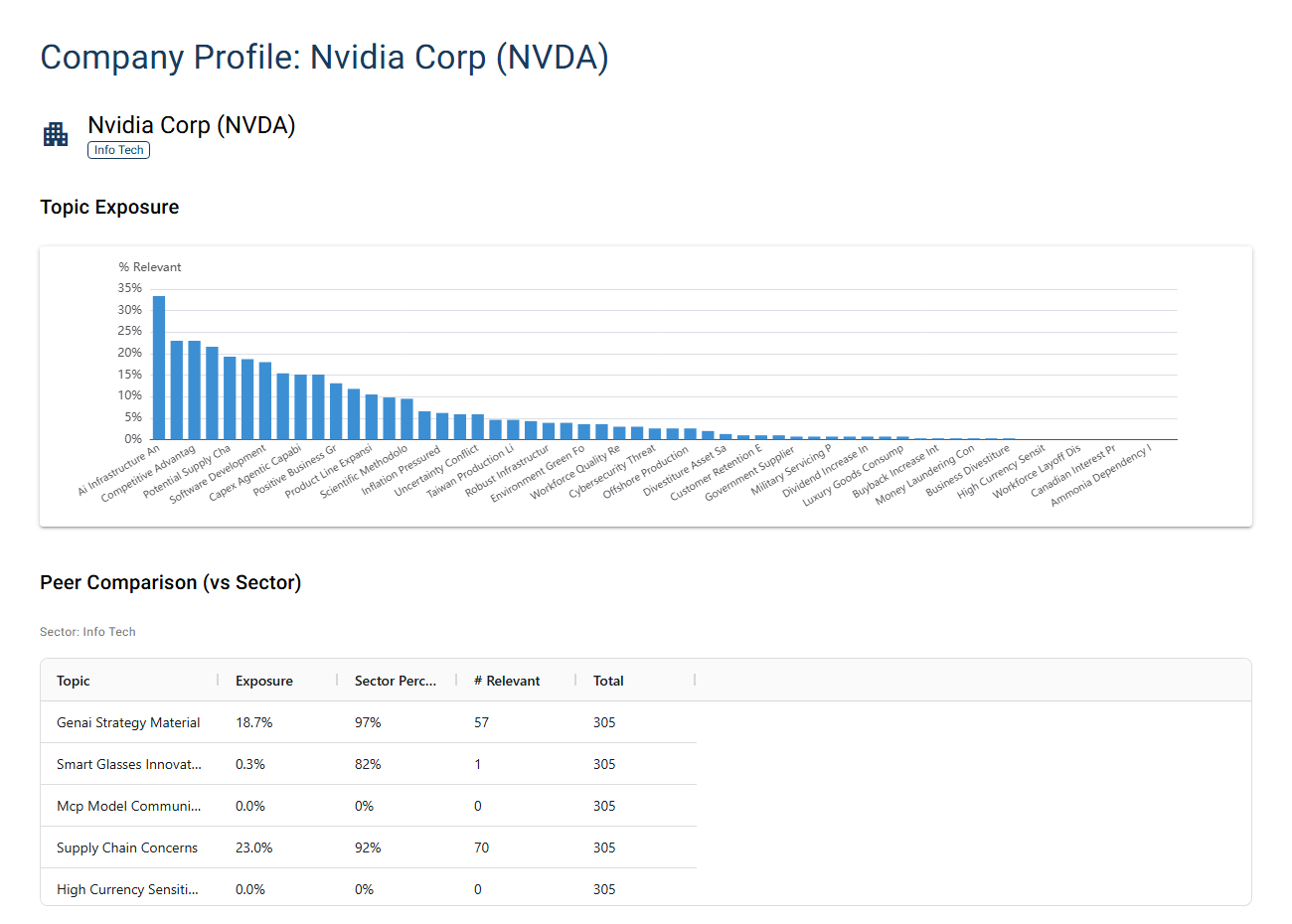}}\\[6pt]
\fcolorbox{black!30}{white}{\includegraphics[width=.8\textwidth]{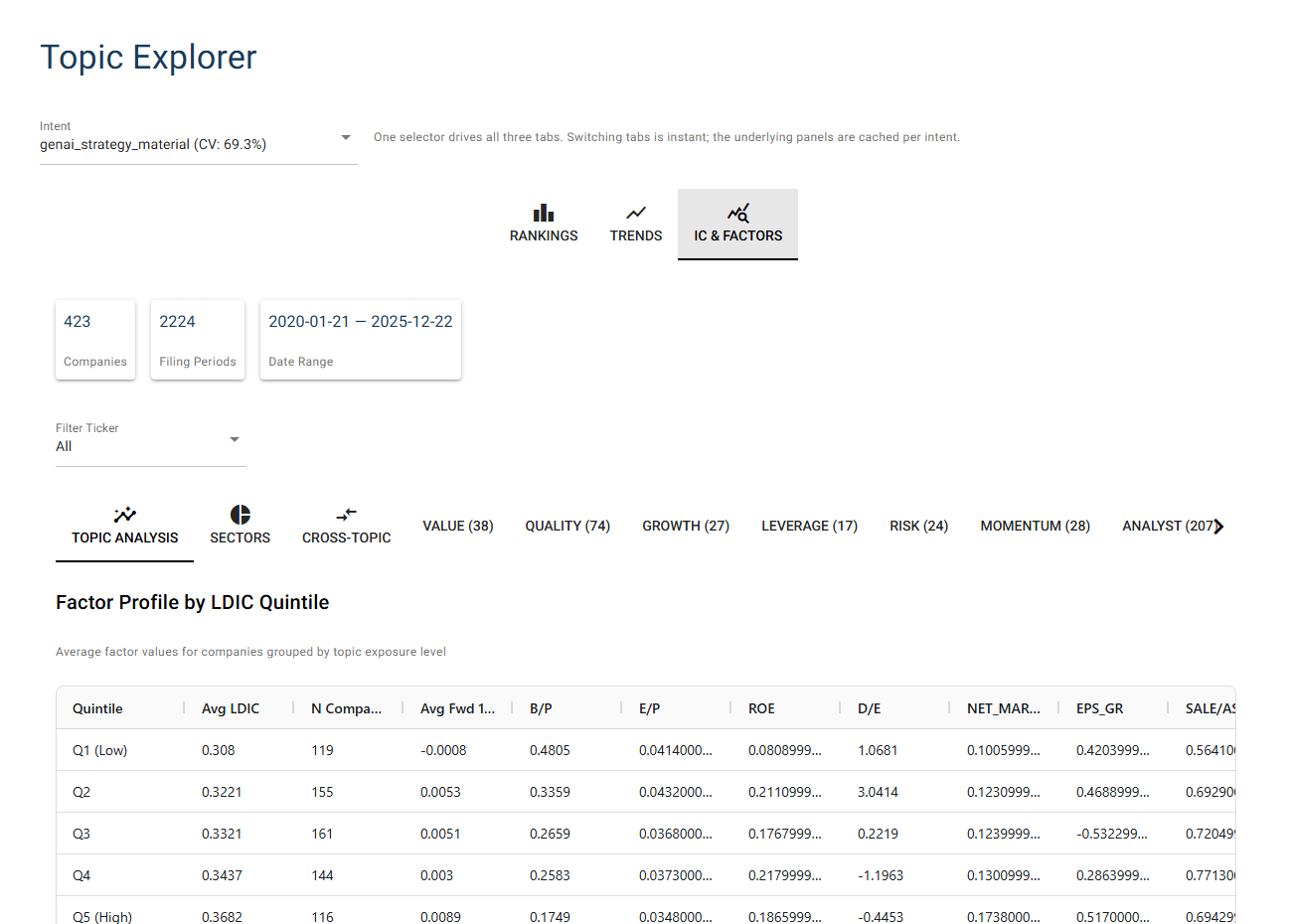}}
\caption{Application views (1 of 2). Top: the company profile, one company's characterization across all active intents, with sector-relative comparison (Table~\ref{tab:profile} recaps it for another company). Bottom: an intent's position in factor space, average style-factor values by exposure quintile, with tabs for sector composition and cross-intent correlation.}
\label{fig:app}\label{fig:appic}
\end{figure*}

\begin{figure*}[p]
\centering
\setlength{\fboxsep}{0pt}
\fcolorbox{black!30}{white}{\includegraphics[width=.8\textwidth]{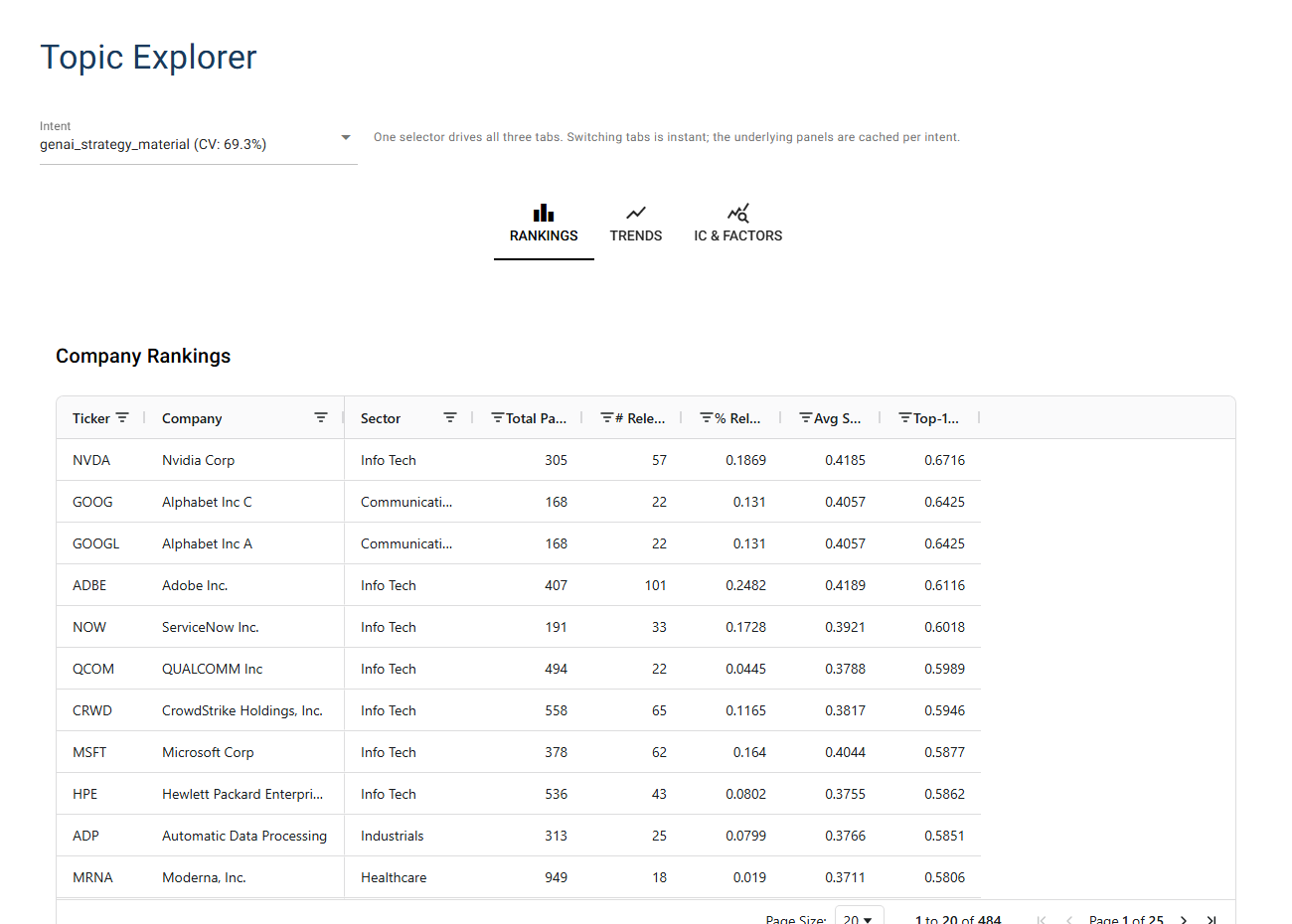}}\\[6pt]
\fcolorbox{black!30}{white}{\includegraphics[width=.56\textwidth]{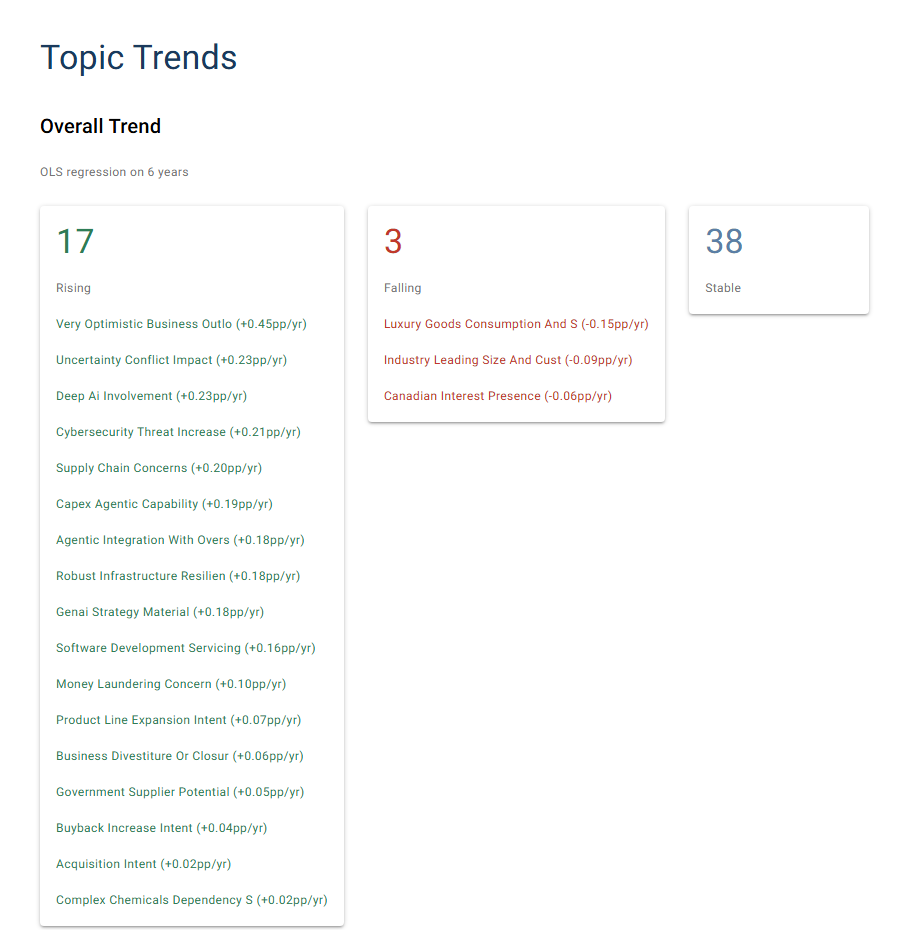}}
\caption{Application views (2 of 2). Top: per-intent company rankings, passage counts, relevance share, and mean score per company, the tabular form of the factor. Bottom: library-wide trends, intents ranked by the slope of their corpus-wide prevalence over six years of filings (the empty right part of the screen is cropped).}
\label{fig:rankings}\label{fig:trends}
\end{figure*}

\section{E. Residualized Information Coefficients}

\begin{figure}[h]
\centering
\includegraphics[width=.85\columnwidth]{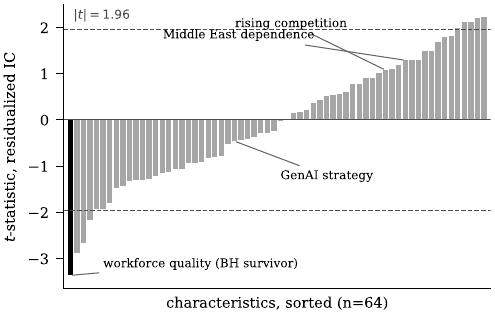}
\caption{Residualized ICs versus subsequent returns: $t$-statistics for all 64 characteristics with panel history, sorted. Eight reach nominal $p<0.05$ (dashed lines at $|t|=1.96$) where ${\sim}3$ would by chance; only workforce quality (black) survives Benjamini-Hochberg at $q=0.10$ ($p=0.0013$ against a threshold of $0.0016$).}
\label{fig:resic}
\end{figure}

Extending the volatility family from the 40 characteristics with a year of history to all 64 (2{,}688 tests) gives 162 nominal hits against 134 expected and one survivor, the year-on-year change of a quantum-computing intent against three-month realized volatility, which we do not interpret given the post hoc extension of the family. Per characteristic, the monthly Spearman correlation between the residualized characteristic and the residualized next-month return is averaged over the panel and tested with a plain $t$-test on the monthly series (the series show no persistence, median lag-1 autocorrelation $0.05$, so a HAC correction would only shrink the variance). Residualization regresses both the factor and the return on the standard style factors plus sector membership in each cross-section and keeps the residuals: both sides, because a characteristic correlated with a style would otherwise be credited with the style's return; and the family is judged by false-discovery control because every characteristic in the library is tested. The family covers the 69 months from February 2020 to October 2025 for which style-factor data exist. The dashboard's own display residualizes the characteristic only and correlates it with the raw return; on that definition five characteristics are nominal at $p<0.05$ and none survives correction (workforce quality $t=-3.1$), so the survivor depends on the specification and is reported as such.

\paragraph{The surviving characteristic} Figure~\ref{fig:wfpath} (main text) shows the cumulative residualized IC of workforce quality and retention: weakly negative through 2022 (mean monthly IC $-0.015$, $t=-1.5$ over 34 months) and steadily negative afterwards ($-0.031$, $t=-3.2$ over 35 months), so companies that discuss workforce quality more earned lower residual returns in the period in which expectations about automation changed. The split date was chosen after inspection and the family result does not depend on it; the series is a candidate account of a repricing of labor-dependent firms that the tool makes visible, not a claim of alpha. Orthogonalizing the characteristic to the workforce-layoff characteristic, which shares its sign, leaves it intact ($t=-3.0$ overall, $-2.8$ after 2022; the two residuals correlate at 0.12 across companies).

\paragraph{Industry groups in place of sectors, and the covariate vintage} Sector dummies leave industry-group tilts in place (a semiconductor or a staffing tilt inside Information Technology or Industrials), so the family was re-run with the 24 GICS industry-group dummies in place of the 10 sector dummies, both sides residualized as above, on the same stored panel (sectors nest in industry groups, so the stored sector residual can be residualized further without loss). The run uses the style-factor data as loaded on 2026-09-08; the family reported above was frozen on 2026-09-07, and the refreshed style data alone move its sector version from $t=-3.36$ to $-2.93$ for workforce quality (4 nominal hits, no survivor at $q=0.10$). On that common footing, industry groups give $t=-2.75$ (11 nominal hits; the survivor is a customer-retention characteristic at $t=-3.37$, workforce quality second at $p=0.0076$ against a threshold of $0.0031$); the pre-2022 window is $-0.44$ with sectors and $-0.17$ with industry groups, the post-2022 window $-3.66$ and $-3.52$. The sign, the concentration after 2022, and the rank within the family are unchanged by the finer control; survival of the correction at $q=0.10$ depends on the covariate vintage and is reported as marginal.

\section{F. Deployment Requirements and Lessons}

Compute requirements are low: every component except labeling runs on a small local machine. The embedder is a 0.3B-parameter encoder that runs on a CPU, an integrated accelerator, or any local GPU; the corpus embeds once into roughly a gigabyte of memory-mapped vectors, after which passage vectors are read by offset with no model in the loop. Training a head is a logistic regression on a few hundred pair-feature rows and takes seconds; scoring the whole corpus for one intent is a single matrix product against the memory-mapped store and completes in under a minute. The dashboard, refresh job, agent door, and experiment ledger are ordinary Python services over Parquet and SQLite files; no database server, queue, or cluster is required.

The only hosted-model dependency is the small per-intent labeling budget at build time. Experiment~3 shows that lightweight labelers (including small ``flash''-class models) produce heads that transfer at AUROC 0.83 to 0.94 against other labelers' judgments, which suggests that dependence on a particular hosted model may be limited. Evaluation of open-weight labeling models, which would allow a fully local or air-gapped deployment, remains future work. Embedding throughput is the practical bottleneck (single-digit passages per second sustained on long runs with the local encoder), which is why the cache is append-only and the daily refresh embeds only new passages.

\paragraph{Dependence on model cost} Lower inference cost could make exhaustive reading affordable, and a long-context model could read a filing whole; neither removes the need for the pipeline, because both ask the model to quantify over hundreds of pages, whereas distillation asks only for a local judgment of one passage against one rubric. The components that do not depend on model cost, panel construction, persistence measurement, and governance, are those the system is built around. Two properties also survive any fall in model cost: validation is easy because the scored object is one passage against one rubric, and a simple head over frozen embeddings is easier to understand and to hold to a quality standard than a generation-dependent model, whose behavior moves with every model release.

\paragraph{A data lesson found while preparing this paper} Identifier hygiene is a validation step. A security resolver that mapped tickers globally assigned about one corpus ticker in ten to a foreign security sharing the ticker, with the wrong name, sector, and identifier, and every sector-relative number and every return join was affected until the resolver was changed to prefer US listings; the sector-demeaned macro and event correlations in Appendix~C are the corrected values (lower by 0.01 to 0.07 than the first run), and the parametric arm of Experiment~2 was re-queried under the corrected names. Security mapping, mergers and ticker reuse, and filing-format changes are the same class of error, and each is checked before any market join.

\paragraph{Two lessons in detail}

\emph{Joining text with market data:} Scores are transported to the month-end grid every other factor uses, entering in the filing month and carried forward, never back. A join that departs from this grid changes the number and the power of the cross-sections and, with them, the count of nominal hits, so the transport is fixed in code and every family is judged under a false-discovery budget: on the common grid, 1{,}680 volatility tests yield 91 nominal hits against 84 expected and none survives correction. Lesson: when factors are cheap, the number of tests is the quantity to govern.

\emph{Sparse intents:} Every weak spot in this paper occurs where positives are scarce in the training sample: the heads more than 0.05 below the reference's split-half reliability (inventory build-up, workforce layoffs), the labeler pair that agrees least (climate reallocation, 11 to 23 positives per 300 labels), and the widest drift between scoring versions. Lesson: prevalence is the first number to read, so the build report shows it before accuracy, and an intent with a handful of positives is a prevalence finding (tariff reshoring, Appendix~A), not a characteristic. On sparse intents the continuous estimate is also the better one: against the graded reference (mean rubric score in place of the share above the threshold) the distilled ranking reaches 0.66 on inventory build-up, against 0.47 on the thresholded target, and on Taiwan production, acquisition intent, and workforce layoffs a few retrieved reads per company do better still (Appendix~C).

\section{G. Human Validation}

\paragraph{Protocol} The study is blind and three-armed by design: company names are masked so that recognizing the company cannot inform relevance, scores are hidden so that the annotator cannot anchor on them, and the background arm checks the classifier's low scores and not only its top ranks. 374 passages were sampled across 22 intents and 221 companies in three arms: the classifier's top-ranked passages per intent, cosine's top-ranked passages, and a background arm of low-probability passages; company names are masked and the review tool cannot display model scores. Each annotator grades a passage on the intent's 0 to 5 rubric (relevant at $\geq 3$) or marks it unsure; a side-by-side mode shows one classifier pick and one cosine pick for the same intent in random left-right order and asks which better matches the intent, with a tie allowed. A shared anchor block is graded by both annotators for inter-annotator agreement, and the training pool overlap gives LLM-versus-human agreement. Precision intervals are Wilson 95\%; the head-to-head rate is tested with a two-sided binomial test, and the positional check exists because a side-by-side comparison can carry a left-right bias.

\begin{table}[h]
\centering
\small
\setlength{\tabcolsep}{4pt}
\begin{tabular}{@{}p{3.9cm}rl@{}}
\toprule
Measure & $n$ & Value \\
\midrule
Precision of top-ranked passages, classifier & 22 & 0.64 [0.43, 0.80] \\
Precision of top-ranked passages, cosine & 33 & 0.48 [0.33, 0.65] \\
\quad difference, Fisher exact & & $p=0.20$ \\
Head-to-head, classifier pick preferred & 33 & 0.61 [0.44, 0.75], $p=0.15$ \\
\quad ties & 19 & \\
LLM vs.\ human, within one rubric level & 25 & 0.72 \\
LLM vs.\ human, quadratic-weighted $\kappa$ & 25 & 0.59 \\
Human vs.\ human, quadratic-weighted $\kappa$ & 8 & 0.86 \\
Background arm (probability $\le 0.35$) judged relevant & 19 & 0 of 19 \\
Positional check, left option chosen & 33 & 58\% ($p=0.49$) \\
Median grading time per passage & 107 & 34 s \\
\bottomrule
\end{tabular}
\caption{Blind human validation, interim (107 labels from two annotators). The positional check confirms no left-right bias in the head-to-head mode.}
\label{tab:human}
\end{table}

\section{H. Statistical Measures Used}\label{app:stat_measures}

Table~\ref{tab:measures} defines each measure at the level a reader outside quantitative finance needs to follow the text.

\begin{table}[ht]
\centering
\scriptsize
\setlength{\tabcolsep}{3pt}
\renewcommand{\arraystretch}{1.05}
\begin{tabular}{@{}p{2.2cm}p{4.15cm}p{1.15cm}@{}}
\toprule
Measure & What it answers & Used in \\
\midrule
nDCG@10 & Quality of a ranked top ten: how many relevant items appear, weighted toward the top; 1 is perfect. & head \\
Spearman rank correlation $\rho$ & Do two scorings order the companies the same way? $-1$ to $1$, insensitive to scale. & Exp.~1, 3, 4; placement \\
Percentile bootstrap CI & How much would the statistic vary if the companies were resampled? & throughout \\
Paired bootstrap difference & Difference between two methods evaluated on the same resampled companies, which removes the shared sampling noise. & Exp.~1 \\
Split-half reliability; Spearman-Brown & How well does the reference read agree with itself on two halves of the evidence; the correction estimates full-length agreement. & Exp.~1 \\
Partial rank correlation & Correlation with company size after removing what the reference score explains. & Exp.~2 \\
AUROC & Probability that a random relevant passage scores above a random irrelevant one; 0.5 is chance, 1 is perfect. & head; Exp.~3 \\
Cross-validated accuracy & Share of held-out labels the head reproduces, averaged over rotated folds. & build report \\
Quadratic-weighted $\kappa$ & Agreement between two graders on the 0 to 5 scale with chance removed; larger disagreements weigh more. & Exp.~3; App.~G \\
Fisher exact; binomial test & Do two small-sample rates differ, or does a win rate differ from one half, beyond chance? & App.~G \\
12-month rank autocorrelation & Spearman correlation between a factor now and the same factor twelve months later. & Exp.~4 \\
Style/sector $R^2$ & Share of a factor's cross-company variance explained by standard style factors plus sectors; the complement is new information. & placement \\
Information coefficient (IC), residualized & Rank correlation between the factor and next-month returns, after removing from both what standard factors explain. & placement; App.~E \\
Benjamini-Hochberg (FDR) & Given many tests, limits the expected share of false discoveries among the hits to $q$. & placement \\
Market-controlled beta & Slope of a stock's daily return on a series, holding the market return fixed; the absolute value measures sensitivity regardless of sign. & orthogonal \\
Sector demeaning & Subtracting each sector's mean from both sides so that sector membership cannot drive the correlation. & orthogonal \\
Quintile spread & Mean of the top exposure fifth minus the bottom fifth, with a bootstrap CI. & orthogonal \\
Wilson interval & Confidence interval for a proportion that behaves well at small $n$. & App.~G \\
\bottomrule
\end{tabular}
\caption{Statistical measures used in this paper.}
\label{tab:measures}
\end{table}

\section{I. Alternative Routes}

\begin{table}[ht]
\centering
\scriptsize
\setlength{\tabcolsep}{3pt}
\renewcommand{\arraystretch}{1.05}
\begin{tabular}{@{}p{2.05cm}p{2.5cm}p{2.95cm}@{}}
\toprule
Route & Gives & Lacks \\
\midrule
Dictionary and keyword screens \citep{loughran2011liability} & transparent, free & the topic, not the condition; a lexicon per question \\
Vendor text factors (sentiment, corpus averages) & maintained, persistent, point-in-time & a fixed menu of questions; no custom intent \\
Embedding search, retrieval-augmented QA \citep{karpukhin2020dpr,thakur2021beir} & any question, evidence-linked & an answer per query, not a maintained variable; topical \\
Ask the LLM, no documents \citep{lopezlira2023chatgpt,jha2024chatgpt} & no infrastructure & look-ahead contamination, prominence bias, a training cutoff \citep{glasserman2023lookahead} \\
Exhaustive LLM reading & faithful to disclosure & cost recurring per filing and per question (Figure~\ref{fig:compute}) \\
\midrule
This system & any sentence to a maintained, validated, governed characteristic & one labeling budget per intent; one small hosted dependency \\
\bottomrule
\end{tabular}
\caption{Routes from a natural-language question to a per-company number, with what each provides and lacks.}
\label{tab:routes}
\end{table}

\end{document}